\documentclass[twoside,11pt]{article}
\usepackage{amsthm}
\usepackage[preprint]{jmlr2e}
\usepackage{amsmath,mathtools,bm,booktabs,array}
\usepackage{xcolor,float}
\hypersetup{
  pdftitle={The Topology and Geometry of Error Floors in Learning: SCNNs and Other Causal Learners under Noisy Hodge Laplacian Feedback},
  pdfauthor={U Jin Choi},
  pdfsubject={Learning on simplicial complexes},
  pdfkeywords={error floors, Hodge Laplacian, simplicial neural networks, Euler characteristic, L2-Betti numbers}
}
\theoremstyle{plain}
\newtheorem{jtheorem}{Theorem}
\newtheorem{jproposition}{Proposition}
\newtheorem{jlemma}{Lemma}
\newtheorem{jcorollary}{Corollary}
\theoremstyle{definition}
\newtheorem{jexample}{Example}
\newtheorem{jdefinition}{Definition}
\newtheorem{jassumption}{Assumption}
\theoremstyle{remark}
\newtheorem{jremark}{Remark}
\newcommand{\sdr}{\sigma_{\mathrm{dr}}}
\newcommand{\what}{\hat\omega}
\newcommand{\wstar}{\omega^*}
\newcommand{\Ex}{\mathbb{E}}
\newcommand{\Vnoise}{\mathcal{V}}
\newcommand{\Dlag}{\mathcal{D}}
\newcommand{\lstar}{\lambda_k^*}
\ShortHeadings{Error Floors in Hodge Feedback Learning}{Choi}
\firstpageno{1}

\begin{document}

\title{The Topology and Geometry of Error Floors in Learning:\\
SCNNs and Other Causal Learners under Noisy Hodge Laplacian Feedback}

\author{\name U Jin Choi \email ujchoi@kaist.ac.kr \\
       \addr Department of Mathematical Sciences\\
       KAIST}

\maketitle

\begin{abstract}%
We study strictly causal prediction of a drifting cochain when the learner
receives only noisy relative Hodge-Laplacian feedback. Detector-wise invariance characterizes local residual energies; for identical
quadratic detectors the learning signal is exactly the Hodge-Laplacian
gradient. The harmonic nullspace is invisible to this channel
and contributes exactly the Betti number times accumulated drift variance to
optimal mean-square risk. On positive modes, Gaussian random-walk drift yields
a scalar Riccati recursion and a stationary floor controlled per mode by the
smallest positive eigenvalue. We prove a sharp
noise--tracking-lag product inequality for linear filters and an analogue for
causal predictors admitting a uniform noise--lag pair. A shared local gradient
update with the prescribed step size is within a factor $4/(1+\sqrt5)$ of the
optimal positive-mode stationary risk under the stated stability condition;
the constant is sharp for that step size, not minimax over common step sizes.
With common noise and drift laws across degrees, alternating sums of optimal
risks equal the Euler characteristic times accumulated drift variance. We also give uniform estimates, trace-defined covariance densities on regular
coverings, and reproducible finite-complex checks. The bounds concern the
information channel, not the expressivity of arbitrary neural networks.
\end{abstract}


\section{Introduction}

This paper studies a tracking problem in which the target is a
cochain on a simplicial complex and the information is \emph{relative}
--- it reports residuals of the prediction error, never the error
itself.  Let $K$ be a finite
simplicial complex, $C_k$ the real $k$-cochains, and
$L_k=B_k^\top B_k+B_{k+1}B_{k+1}^\top$ the Hodge Laplacian.  The target
$\wstar_t\in C_k$ drifts as a Gaussian random walk with per-coordinate
increment variance $\sdr^2$, starting from a known $\wstar_0$.  The
learner holds a prediction $\what_t$ and receives only the noisy
Hodge-Laplacian feedback
\[
 g_t=L_k(\what_t-\wstar_t)+\zeta_t,\qquad
 \operatorname{Cov}(\zeta_t)=\varsigma^2 L_k^{\alpha},
 \quad 0\le\alpha<2,
\]
with $\zeta_t$ independent of the drift; $\alpha=0$ is isotropic
feedback noise, and $\alpha=1$ arises when the noise enters through
the residuals themselves.  Prediction is strictly causal: $\what_t$
may depend on $g_0,\ldots,g_{t-1}$ and on independent randomness, but
not on $g_t$ or later signals.  Which part of the prediction error
$\Ex\|\what_t-\wstar_t\|^2$ is then irreducible for \emph{every}
causal learner, and which part can a designer still move by changing
the complex, the step size, or the measurements?

Simplicial convolutional neural networks (SCNNs) and Hodge polynomial
filters propagate signals across oriented simplices using boundary
and coboundary operators \citep{ebli,yangSCNN,yangFilters,lim}.  Such
architectures may include identity maps or receive direct labels; they
are not intrinsically unable to represent harmonic cochains, and
nothing here limits representation.  The results limit an information
channel: they apply to any causal implementation that learns about
the target only through the feedback above, including an
appropriately constrained SCNN, and stop applying once additional
target information is given.  A harmonic error $h\in\ker L_k$
satisfies $B_kh=0$ and $B_{k+1}^\top h=0$: it produces no boundary
imbalance and no circulation residual, so the feedback is unchanged
if $h$ is added to the error, even without noise.  Harmonic drift is
therefore invisible, and its contribution to the optimal risk
accumulates without bound.  Positive modes are visible but weakly
when their eigenvalue $\lambda$ is small; there the price of tracking
a drifting target through noisy feedback is a positive stationary
floor, controlled per mode by the smallest positive eigenvalue
$\lambda_+$ (written $\lstar$ in Section~3).

\paragraph{Where the channel comes from.}
We do not claim that standard SCNN training, or any named deployed system,
satisfies this channel exactly.  The model idealizes three situations in which
relative feedback is what is available.  First, a
relative-measurement sensor network: sensors report differences,
boundary imbalances $B_kx$, and circulation residuals
$B_{k+1}^\top x$ of an error field $x$, but no absolute value, so
there is no reference against which a harmonic component could be
read off.  Error scaling under relative measurements and network
coherence are classical for graphs \citep{r1,r2,barooah2009}; this is
the higher-order, strictly causal, drifting-target analogue, not a
claim about those systems.  Second, a distributed system whose units
report only residuals --- imbalance at their faces, circulation
around their cofaces --- so the aggregate signal is a
Hodge-Laplacian-type residual; balanced Hodge Laplacian consensus
already relates harmonic limits to higher-order dynamics
\citep{ziegler}.  Third, a learner receiving no labels and only the
gradient of a residual energy: if local detectors on faces and
cofaces are silent on differences and on through-flow, respectively,
identical quadratic detectors yield exactly the Hodge-Laplacian
gradient, and unequal detectors a weighted Hodge Laplacian with the
same kernel (Section~2, Theorems~1--2).  From that point the exact
linear channel is stipulated; a local linearization alone does not
justify the quantitative bounds.

\paragraph{When the channel breaks.}
Because the obstruction is informational, it can be bought away;
Table~\ref{tab:channel} says what purchase suffices.  The criterion
is the remark following Theorem~2: full removal requires the added
observations to be injective on $\ker L_k$, a space of dimension
$\beta_k$, the $k$-th Betti number; any harmonic direction they all
annihilate remains invisible and keeps drifting.  Reweighting the
existing detectors changes nothing structural --- the kernel is
preserved and $\lstar$ moves only within the weight ratio
(Theorem~2) --- although the index law below need not survive
unequal weights.

\begin{table}[t]
\centering
\footnotesize
\begin{tabular}{@{}p{0.33\linewidth}p{0.61\linewidth}@{}}
\toprule
Added information & Effect on the conclusions \\
\midrule
Direct labels, or absolute values on enough simplices
& The harmonic component becomes observable insofar as the labels are
injective on $\ker L_k$; the forced term $\beta_k\sdr^2t$ of
Theorem~4 disappears and the floors below do not apply. \\
Identity (skip) path in the architecture
& Helps \emph{represent} harmonic outputs but creates no information:
if its input is only the feedback record, every conclusion stands.
It breaks the channel only if it carries measured signal or labels. \\
Circulation observations $\langle c,\what_t-\wstar_t\rangle$ for
cycles $c$
& These pair nontrivially with harmonic cochains, unlike the
coboundary residuals $B_{k+1}^\top x$ already in the channel.  They
remove exactly the harmonic directions they separate. \\
A harmonic measurement, e.g.\ of the projection of the error onto
$\ker L_k$
& The linear-in-$t$ harmonic growth is no longer forced.  The
replacement floor depends on the added channel's noise and is outside
the theorems below. \\
More feedback of the same kind, larger batches, more parameters
& No structural change: batch size cancels in the product inequality,
and architecture acts as a preconditioner that drops out of the bound
under its finiteness condition (remark and proposition after
Theorem~3). \\
\bottomrule
\end{tabular}
\caption{How the conclusions change when the stipulated channel is
enlarged.  Only information that separates points of $\ker L_k$ can
remove the harmonic floor.}
\label{tab:channel}
\end{table}

\paragraph{Contributions.}
The paper has three core contributions and two extensions.

\emph{Core 1: detectors force the Hodge Laplacian.}  Detector-wise
invariance characterizes local boundary and coboundary residual
energies; identical quadratic detectors yield the exact
Hodge-Laplacian gradient, and unequal detectors preserve the harmonic
kernel and rescale $\lstar$ within the weight bounds (Theorems~1--2
and the corollary following them).  The channel is thus derived from
locality and silence axioms, not postulated as an architecture.

\emph{Core 2: a sharp product inequality and the exact Bayes floor.}
For linear filters, output noise variance $\Vnoise$ and squared
tracking lag $\Dlag$ obey
$\sqrt{\Vnoise}\sqrt{\Dlag}\ge\tfrac12\kappa_K$, where
$\kappa_K=\varsigma\lambda_+^{\alpha/2-1}$ in the main noise model,
with a sharp frontier attained at every prescribed finite lag
(Theorem~3); the same inequality and frontier hold for any causal
predictor, linear or not, admitting a uniform noise--lag pair
(Theorem~5).  The exact optimal risk separates the two mechanisms:
the harmonic contribution is exactly $\beta_k\sdr^2t$, while each
positive mode has a scalar Riccati recursion with stationary floor
$p(\lambda)$ between $\sdr\varsigma\lambda^{\alpha/2-1}$ and
$\sdr^2+\sdr\varsigma\lambda^{\alpha/2-1}$ (Theorem~4).  A shared
local gradient update nearly attains this floor: under isotropic
noise ($\alpha=0$), the prescribed step size $\eta=\sdr/\varsigma$
with $0<\eta\lambda_{\max}\le1$ is within a factor $4/(1+\sqrt5)$ of
the optimal positive-mode stationary risk in every mode, with no
per-mode tuning (Theorem~6).  This constant is sharp for that
prescribed step size, not minimax over common step sizes.

\emph{Core 3: an index law across degrees.}  With common drift and
noise laws in all degrees and separate feedback per degree, the
alternating sum of optimal risks is exactly
$\sum_k(-1)^kE_k(t)=\chi(K)\sdr^2t$, where $\chi(K)$ is the Euler
characteristic: all positive-spectrum dependence cancels, and the
steady non-harmonic floors of even and odd degrees balance
(Theorem~7 and its corollary).  This is a stochastic specialization
of the discrete supertrace identity, not a new general index theorem,
and agreement with the alternating sum alone is not evidence of
near-optimal tracking in any single degree.

\emph{Extension 1: uniformity and local limits.} Under a common
spectral-norm bound, normalized optimal risk is uniformly close to
$\beta_k/N_k$ at an explicit rate (Theorem~8), and locally convergent
families have convergent normalized risks and Betti densities
(Theorem~9): the floors are properties of local wiring statistics.

\emph{Extension 2: regular coverings and the critical dimension.}
On regular coverings the risk extends as a trace-defined covariance
density per unit piece --- harmonic density the $L^2$-Betti number
$b_k$, positive-spectrum density $\Phi_k$ --- and the index law
persists per unit piece (Theorems~10--11).  Finiteness of $\Phi_k$
(``learnable in bulk'') is decided by comparing the Novikov--Shubin
exponent $d_k$ with $2-\alpha$, equality being left to an integral
test (Theorem~12); it does not assert $b_k=0$, and when $b_k>0$ the
harmonic density still grows linearly in $t$.  The densities are homotopy invariant for pull-back coverings
(Theorem~13), node learnability is classified by deck group and $\alpha$
(Theorem~14), and Euclidean and hyperbolic closed surfaces fall on opposite
sides (Theorem~15); Appendix~B treats commuting deck groups.  These are trace
densities, not an $\ell^2$-valued stochastic process.

\paragraph{Practical implications.}
Three design decisions should not be confused. First, \emph{what to
buy}: removing the harmonic floor requires at least $\beta_k$
linearly independent measurements injective on $\ker L_k$ --- labels,
cycle pairings, or a harmonic projection (Table~\ref{tab:channel}).
More residual feedback or a larger network cannot substitute, since
they leave $\ker L_k$ unobserved; lower noise $\varsigma$ only shrinks
the positive-mode floor. Second, \emph{how to step}: with isotropic
noise, one common step size $\eta=\sdr/\varsigma$, checked against
$\eta\lambda_{\max}\le1$, captures the optimal positive-mode risk up
to $4/(1+\sqrt5)<1.237$; no step size touches the harmonic term.
Third, \emph{what to redesign}: $\beta_k$ and $\lambda_+$ control
different failures. Reducing $\beta_k$ changes the regime --- filling
an open triangle removes $\beta_1$ and replaces harmonic growth by a
stationary floor (Example~1) --- while $\lambda_+$ sets that floor's
size per mode, of order $\sdr\varsigma\lambda_+^{\alpha/2-1}$. At
fixed $\chi(K)$ the index law fixes the alternating sum, so redesign
redistributes irreducible error among degrees but cannot reduce that
total. Noise geometry is also a design variable: residual-borne noise
($\alpha=1$) softens the $\lambda_+$-penalty and moves the critical
dimension $2-\alpha$.

\paragraph{Related work: a boundary map.}
Table~\ref{tab:related} summarizes the five literatures closest to this
paper and the exact point at which each stops.  The comparison is targeted,
not exhaustive, but it is organized so that every classical ingredient we use
is credited and the remaining claim is visible.

\begin{table}[t]
\centering
\footnotesize
\begin{tabular}{@{}p{0.24\linewidth}p{0.34\linewidth}p{0.34\linewidth}@{}}
\toprule
Literature & What it already gives & What is added here \\
\midrule
Kalman/Muth tracking & Scalar optimal prediction; exponentially weighted
forecasting for a random walk plus noise & Assembly over all cochain degrees;
harmonic Betti term; alternating sum over degrees \\
Relative measurement, coherence, distributed estimation & Error scaling from
relative measurements; coherence limits of local feedback; consensus-based
distributed Kalman filtering & Strictly causal prediction of a drifting
cochain from Hodge-Laplacian feedback alone; exact risk identities rather
than network-size scaling laws \\
Online and nonstationary learning & Dynamic regret against a moving
comparator; drift--noise tradeoffs and momentum lag & Exact mean-square risk
under a noisy relative channel; sharp noise--lag product inequality; an
irreducible harmonic component \\
SCNNs and Hodge dynamics & Architectures, filters, diffusion, consensus,
online/autoregressive/Gaussian-process models on complexes & An
architecture-independent lower bound for one stipulated information channel \\
Index and $L^2$ invariants & McKean--Singer cancellation; $L^2$-Betti
numbers; approximation and homotopy invariance & Identification of a
stochastic prediction risk as the spectral function to which the cancellation
applies \\
\bottomrule
\end{tabular}
\caption{Boundary map for the closest literatures.  The contribution is the
exact separation of harmonic, positive-mode, and alternating-sum risk under
strictly causal Hodge-Laplacian feedback.}
\label{tab:related}
\end{table}

The Hodge decomposition and SCNN construction are established
\citep{lim,yangSCNN,yangFilters}; diffusion on complexes is treated by
\citet{schaub2020}, balanced Hodge-Laplacian consensus by
\citet{ziegler}, and online, autoregressive, and Gaussian-process
models on complexes use different observation and loss models
\citep{yangOnline,krishnan,yangGP}. The scalar steady-state optimum is
the Kalman predictor \citep{r11}, in exponentially weighted form due
to \citet{muth}; relative-measurement estimation, coherence limits,
and consensus-based distributed Kalman filtering are classical
\citep{r2,barooah2009,r1,olfatiSaber2007}. Those works typically use
anchoring or consensus communication; here one strictly causal learner
predicts a drifting cochain from Hodge-Laplacian feedback alone, and
the floor is an exact risk identity rather than a network-size scaling
law.

Dynamic-regret theory, from \citet{zinkevich2003} to
\citet{zhangLuZhou2018}, and nonstationary stochastic optimization
\citep{cutler,sahu} compare cumulative loss against a moving comparator
under observed losses or gradients. Here performance is exact
mean-square prediction risk through a noisy relative channel, and the
tradeoff is a sharp product inequality between output noise variance
and squared impulse-response lag, distinct from the localization of
\citet{agaskar} and involving no commutator or universal constant
(cf.\ \citep{r18}). Finally, the alternating sum is the
McKean--Singer cancellation \citep{r16,knill,r9}; $L^2$-Betti numbers
originate with \citet{atiyah1976}, and approximation, low-frequency
behaviour, homotopy invariance, and the group classification rest on
\citep{r14,r15,r8,r7,r21,r12}. We claim no new index theorem: the
contribution is that a stochastic prediction risk is a common spectral
function to which the cancellation applies. The static
cochain-recovery problem (noisy data $Dx$, fixed target) has different
assumptions and loss and is not treated here.

Sections~2--5 prove the core contributions, Section~6 checks the
finite-complex formulas on synthetic examples (not a trained nonlinear SCNN
benchmark), Sections~7--8 develop the extensions, and Sections~9--10 state
interpretation, scope, limits, and the assumptions on which each conclusion
depends.

\section{Relative learners and the Hodge Laplacian}
$K$ is a finite simplicial complex with oriented simplices, $C_k$ the real $k$-cochains with orthonormal
basis $(1_\sigma)$. For a $(k-1)$-simplex $\rho$ and a $k$-simplex $\sigma$ let $[\rho\!:\!\sigma]\in\{0,\pm1\}$ be the incidence
number, non-zero exactly if $\rho\subset\sigma$. Then $(B_k\omega)_\rho=\sum_\sigma[\rho\!:\!\sigma]\omega_\sigma$,
$(B_k^\top\theta)_\sigma=\sum_\rho[\rho\!:\!\sigma]\theta_\rho$, and
$B_k B_{k+1}=0$ reads
\begin{equation}
 \sum_\sigma [\rho\!:\!\sigma][\sigma\!:\!\tau]=0\qquad\text{for all }\rho,\tau.
 \tag{1}
\end{equation}
If $\rho\subset\tau$, $\tau=\rho\cup\{v,v'\}$, there are exactly two $\sigma$ with
$\rho\subset\sigma\subset\tau$, namely $\rho\cup\{v\}$ and $\rho\cup\{v'\}$.

Let $x=\what-\wstar\in C_k$ be the error of the learner.
\begin{jdefinition}[Local detectors]
The learner has an energy
\begin{equation}
 \mathcal E(x)=\sum_{\rho\in K_{k-1}}\varphi_\rho(x)+
             \sum_{\tau\in K_{k+1}}\varphi_\tau(x)
 \tag{2}
\end{equation}
with $C^2$ functions; $\varphi_\rho$ depends only on the values $x_\sigma$ with $\sigma\supset\rho$,
and $\varphi_\tau$ only on those with $\sigma\subset\tau$.
\begin{enumerate}
\item[(A1)] \emph{A detector on $\tau$ is silent on differences.}
For $k\ge1$: $\varphi_\tau(x+B_k^\top\theta)=\varphi_\tau(x)$ for all $x\in C_k$,
$\theta\in C_{k-1}$. For $k=0$: $\varphi_\tau(x+a\mathbf{1})=\varphi_\tau(x)$ for all $a\in\mathbb R$.
\item[(A2)] \emph{A detector on $\rho$ is silent on through-flow.}
If $\sigma\ne\sigma'$ both contain $\rho$, then $\varphi_\rho(x+az)=\varphi_\rho(x)$
for all $a\in\mathbb R$, where $z=z_\rho^{\sigma\sigma'}:=[\rho\!:\!\sigma]1_\sigma-[\rho\!:\!\sigma']1_{\sigma'}$.
\end{enumerate}
\end{jdefinition}
For edge flows: values that are differences of node potentials produce no signal around a
triangle, and what enters a node through one edge and leaves through another produces no
signal at the node. The vector $z$ is, up to sign, the part of the boundary of the simplex
$\kappa=\rho\cup\sigma\cup\sigma'$ that is visible from $\rho$: by (1),
$[\rho\!:\!\sigma][\sigma\!:\!\kappa]=-[\rho\!:\!\sigma'][\sigma'\!:\!\kappa]=:s=\pm1$,
so $[\sigma\!:\!\kappa]=s[\rho\!:\!\sigma]$ and $[\sigma'\!:\!\kappa]=-s[\rho\!:\!\sigma']$.
(It is not required that $\kappa\in K$.)

\begin{jtheorem}
For the specified detector family in (2), \textup{(A1)} and \textup{(A2)} hold if and only if each summand is respectively $\varphi_\rho(x)=\psi_\rho((B_kx)_\rho)$ and $\varphi_\tau(x)=\psi_\tau((B_{k+1}^{\top}x)_\tau)$. In that case
\begin{equation}
 \mathcal E(x)=\sum_\rho\psi_\rho((B_k x)_\rho)+
                 \sum_\tau\psi_\tau((B_{k+1}^\top x)_\tau).
 \tag{3}
\end{equation}
Suppose moreover that zero error is a minimum of every $\psi$, and put $w_\rho=\psi_\rho''(0)$,
$w_\tau=\psi_\tau''(0)$, $W_-=\operatorname{diag}(w_\rho)$, $W_+=\operatorname{diag}(w_\tau)$.
Then $w\ge0$ and the learning signal is
\begin{equation}
 \nabla\mathcal E(x)=L_Wx+o(\|x\|),\qquad
 L_W:=B_k^\top W_- B_k+B_{k+1}W_+B_{k+1}^\top .
 \tag{4}
\end{equation}
The remainder vanishes when each detector potential is quadratic. If all detectors are alike,
$w\equiv w_0$, then $L_W=w_0L_k$.
\end{jtheorem}
\begin{proof}
\textquotedblleft Only if\textquotedblright\ is Lemmas~5 and~6 in Appendix~A. \textquotedblleft If\textquotedblright:
$(B_{k+1}^\top B_k^\top\theta)_\tau=0$ and $(B_k z_\rho^{\sigma\sigma'})_\rho=0$,
and for $k=0$ $(B_1^\top\mathbf{1})_\tau=0$; locality is clear. By the chain rule,
\[
 \frac{\partial\mathcal E}{\partial x_\sigma}=
 \sum_\rho[\rho\!:\!\sigma]\psi_\rho'((B_k x)_\rho)+
 \sum_\tau[\sigma\!:\!\tau]\psi_\tau'((B_{k+1}^\top x)_\tau).
\]
At a minimum $\psi'(0)=0$, $\psi''(0)\ge0$, and Taylor's formula gives
$\psi'(s)=\psi''(0)s+o(|s|)$. Inserting,
\[
 \frac{\partial\mathcal E}{\partial x_\sigma}=
 \sum_\rho[\rho\!:\!\sigma]w_\rho(B_k x)_\rho+
 \sum_\tau[\sigma\!:\!\tau]w_\tau(B_{k+1}^\top x)_\tau+
 o(\|x\|)=(L_W x)_\sigma+o(\|x\|).
\]
If $\psi$ is quadratic with minimum at $0$, $\psi'(s)=\psi''(0)s$ exactly.
For $w\equiv w_0$, $L_W=w_0(B_k^\top B_k+B_{k+1}B_{k+1}^\top)$.
\end{proof}
The update of $x_\sigma$ uses only the detectors on the faces and cofaces of $\sigma$,
so gradient descent on $\mathcal E$ is itself a local rule.

\begin{jtheorem}[Unequal detectors]
Let all weights lie in $[w_{\min},w_{\max}]$ with $w_{\min}>0$, and let $L_k\ne0$.
Then $\ker L_W=\ker L_k$, and the smallest positive eigenvalue $\lambda_W^*$ of $L_W$ satisfies
\[
 w_{\min}\lstar\le\lambda_W^*\le w_{\max}\lstar.
\]
\end{jtheorem}
The proof is in Appendix~A.

\begin{jcorollary}[Topology without linearisation]
For arbitrary $\psi$ in (3), $\nabla\mathcal E(x+h)=\nabla\mathcal E(x)$
for all $x\in C_k$ and $h\in\ker L_k$.
\end{jcorollary}
\begin{proof}
$\langle h,L_k h\rangle=\|B_k h\|^2+\|B_{k+1}^\top h\|^2=0$ gives
$B_k h=0$ and $B_{k+1}^\top h=0$. By (3), $\mathcal E(x+h)=\mathcal E(x)$ for all $x$; differentiate in $x$.
\end{proof}

\begin{jremark}[What the axioms exclude]
A detector that reads the value of a single simplex,
$\varphi_\sigma(x)=\frac12\varepsilon_\sigma x_\sigma^2$, violates the silence axioms.
For nonnegative weights it adds $A=\operatorname{diag}(\varepsilon_\sigma)$ to $L_W$. Under the positive-weight assumptions of Theorem 2, $\ker(L_W+A)=\ker L_k\cap\ker A$, by nonnegativity of both quadratic forms. Full removal of the harmonic obstruction therefore requires injectivity of the added observations on that subspace.

\end{jremark}
From now on we stipulate the exact linear channel obtained from identical quadratic detectors of common curvature normalized to one: $L=L_k=B_k^\top B_k+B_{k+1}B_{k+1}^\top$. A local linearization alone does not justify the quantitative bounds. Unequal strictly positive weights preserve the harmonic space but need not preserve the index law.

For clarity, the Betti number below is the dimension of the harmonic kernel, not a count of holes without specifying degree. For the unweighted incidence matrices, $B_kB_{k+1}=0$ implies orthogonality of $\operatorname{im}B_k^\top$ and $\operatorname{im}B_{k+1}$. Since
\[
 \langle x,L_kx\rangle=\|B_kx\|^2+\|B_{k+1}^{\top}x\|^2,
\]
we have $\ker L_k=\ker B_k\cap(\operatorname{im}B_{k+1})^\perp$. The inclusion $\operatorname{im}B_{k+1}\subset\ker B_k$ gives the orthogonal sum $\ker B_k=\operatorname{im}B_{k+1}\oplus\ker L_k$. Thus quotienting by $\operatorname{im}B_{k+1}$ yields $H_k(K;\mathbb R)\cong\ker L_k$ and $\dim\ker L_k=\beta_k$. Here $B_0=0$ and missing boundary maps are zero.

\section{An uncertainty relation for learning}
Assume $L\ne0$. Let $\lstar>0$ be the smallest positive eigenvalue of $L$, $e$ a unit vector with
$Le=\lstar e$, $\Pi$ the orthogonal projection onto $\ker L$ and $\Pi^\perp=I-\Pi$; so $\Pi^\perp e=e$.
The learner holds an output $\what_t\in C_k$ and receives
\begin{equation}
 g_t=L(\what_t-\wstar_t)+\zeta_t,\qquad \Ex\zeta_t=0,\quad
 \operatorname{Cov}(\zeta_t)=C,
 \tag{5}
\end{equation}
with $\zeta_t$ independent in time and independent of the target.
\begin{jassumption}[Fixed feedback-noise scale]
$Ce=ce$ with $c>0$.
\end{jassumption}
Define the effective observation-noise scale by $\kappa_K:=\sqrt c/\lstar$. Our main case is
$C=\varsigma^2 L^\alpha$ with $\varsigma>0$, $0\le\alpha<2$ ($L^0:=I$), for which
$\kappa_K=\varsigma(\lstar)^{\alpha/2-1}$. Here $\alpha=0$ models isotropic feedback noise. The case $\alpha=1$ arises from $\zeta=D^*\xi$, where $D=(B_k,B_{k+1}^\top)^\top$ and $\operatorname{Cov}(\xi)=\varsigma^2 I$, since $\operatorname{Cov}(D^*\xi)=\varsigma^2D^*D$. The constant $\kappa_K$ is not a physical Planck constant.

Since the learner knows $\what_t$, (5) is equivalent to $u_t:=L\what_t-g_t=L\wstar_t-\zeta_t$.
A \emph{linear method} is a sequence of matrices $(\Psi_s)_{s\ge1}$ with
\begin{equation}
 \what_t=\Lambda_t\what_0+\sum_{s=1}^t\Psi_s u_{t-s},\qquad
 \Lambda_t:=I-\sum_{s=1}^t\Psi_s L.
 \tag{6}
\end{equation}
Put $x_a:=\Pi^\perp\Lambda_a e$. This is the non-harmonic error left $a$ steps after the target
jumped by $e$ (up to sign). Define
\begin{equation}
 \Vnoise:=\sum_{s\ge1}\operatorname{tr}(\Pi^\perp\Psi_s C\Psi_s^\top\Pi^\perp),
 \qquad \Dlag:=\sum_{a\ge0}\|x_a\|^2.
 \tag{7}
\end{equation}

\begin{jtheorem}
Under Assumption~1, every linear method with $\Dlag<\infty$ satisfies
\[
 \sqrt{\Vnoise}\sqrt{\Dlag}\ \ge\ \tfrac12\kappa_K .
\]
More precisely, $\mathcal D\ge1$ and
\begin{equation}
 \mathcal V\ \ge\ \kappa_K^2\bigl(\sqrt{\mathcal D}-\sqrt{\mathcal D-1}\bigr)^2. \tag{7a}
\end{equation}
This sharper bound is attained for every prescribed finite $\mathcal D\ge1$. The constant $\frac12$ in the product inequality is optimal in the limit $\mathcal D\to\infty$.
\end{jtheorem}
\begin{proof}
Note $x_0=\Pi^\perp e=e$, so $\Dlag\ge\|x_0\|^2=1$. If $\Vnoise=\infty$ the claim holds.
Let $\Vnoise<\infty$.

\emph{Step 1 (difference).} By (6), $\Lambda_a-\Lambda_{a+1}=\Psi_{a+1}L$. Hence
\[
 x_a-x_{a+1}=\Pi^\perp\Psi_{a+1}Le=\lstar\Pi^\perp\Psi_{a+1}e.
\]

\emph{Step 2 (noise).} Let $R:=C-cee^\top$. For $v=\alpha e+w$ with $w\perp e$, using $Ce=ce$
and $C=C^\top$,
\[
 v^\top Rv=\alpha^2 c+2\alpha\,w^\top Ce+w^\top Cw-c\alpha^2
 =2\alpha c\,w^\top e+w^\top Cw=w^\top Cw\ge0.
\]
So $R\succeq0$, and
\[
 \operatorname{tr}(\Pi^\perp\Psi_s C\Psi_s^\top\Pi^\perp)
 =c\operatorname{tr}(\Pi^\perp\Psi_s ee^\top\Psi_s^\top\Pi^\perp)
 +\operatorname{tr}(\Pi^\perp\Psi_s R\Psi_s^\top\Pi^\perp)
 \ge c\|\Pi^\perp\Psi_s e\|^2.
\]
Summing over $s=a+1$ and inserting Step~1,
\begin{equation}
 \Vnoise\ \ge\ c\sum_{a\ge0}\|\Pi^\perp\Psi_{a+1}e\|^2
 =\frac{c}{(\lstar)^2}\sum_{a\ge0}\|x_a-x_{a+1}\|^2
 =\kappa_K^2\sum_{a\ge0}\|x_a-x_{a+1}\|^2 .
 \tag{8}
\end{equation}

Before telescoping, put $X=(x_0,x_1,\ldots)$ and $Y=(x_1,x_2,\ldots)$ in the Hilbert space of square-summable vector sequences. Since $x_0=e$ is unit, $\|X\|^2=\mathcal D$ and $\|Y\|^2=\mathcal D-1$. The reverse triangle inequality follows from $\|X\|\le\|X-Y\|+\|Y\|$, and (8) then gives
\[
 \mathcal V\ge\kappa_K^2\|X-Y\|^2
 \ge\kappa_K^2(\sqrt{\mathcal D}-\sqrt{\mathcal D-1})^2 .
\]
\emph{Step 3 (telescoping).} For all vectors, $\|x_{a+1}\|^2=\|x_a-(x_a-x_{a+1})\|^2
=\|x_a\|^2-2\langle x_a,x_a-x_{a+1}\rangle+\|x_a-x_{a+1}\|^2$, so
\[
 \langle x_a,x_a-x_{a+1}\rangle
 =\tfrac12\big(\|x_a\|^2-\|x_{a+1}\|^2+\|x_a-x_{a+1}\|^2\big).
\]
Sum over $a=0,\ldots,n-1$:
\[
 \sum_{a=0}^{n-1}\langle x_a,x_a-x_{a+1}\rangle
 =\tfrac12\Big(\|x_0\|^2-\|x_n\|^2+\sum_{a=0}^{n-1}\|x_a-x_{a+1}\|^2\Big)
 \ge\tfrac12(1-\|x_n\|^2).
\]
Since $\Dlag<\infty$, $\|x_n\|\to0$. The left side converges absolutely by (8) and the Cauchy--Schwarz
inequality, so $\sum_{a\ge0}\langle x_a,x_a-x_{a+1}\rangle\ge\frac12$.

\emph{Step 4 (Cauchy--Schwarz).}
\[
 \tfrac12\le\sum_{a\ge0}\langle x_a,x_a-x_{a+1}\rangle
 \le\Big(\sum_{a\ge0}\|x_a\|^2\Big)^{1/2}
 \Big(\sum_{a\ge0}\|x_a-x_{a+1}\|^2\Big)^{1/2}
 \le\sqrt{\Dlag}\cdot\frac{\sqrt{\Vnoise}}{\kappa_K}.
\]

\emph{Step 5 (sharpness).} Take $\Psi_s=\frac{\gamma}{\lstar}(1-\gamma)^{s-1}ee^\top$,
$0<\gamma\le1$. Then $\Lambda_a e=e-\gamma\sum_{s=1}^a(1-\gamma)^{s-1}e=(1-\gamma)^a e$, so
\begin{align*}
 \Dlag&=\sum_{a\ge0}(1-\gamma)^{2a}
       =\frac1{1-(1-\gamma)^2}=\frac1{\gamma(2-\gamma)},\\
 \Vnoise&=\frac{\gamma^2}{(\lstar)^2}\sum_{s\ge1}(1-\gamma)^{2(s-1)}\,e^\top Ce
        =\frac{\gamma^2 c}{(\lstar)^2}\cdot\frac1{\gamma(2-\gamma)}
        =\frac{\gamma\kappa_K^2}{2-\gamma},
\end{align*}
Write $r=1-\gamma$. Then $\mathcal D=(1-r^2)^{-1}$ and $\mathcal V=\kappa_K^2(1-r)^2/(1-r^2)$. For any prescribed finite $d\ge1$, choose $r=\sqrt{1-1/d}$ (if $d=1$, use the one-tap filter $\gamma=1$). Since $\sqrt d-\sqrt{d-1}=\sqrt d(1-r)$, equality holds in (7a). The product $\Vnoise\Dlag=\kappa_K^2/(2-\gamma)^2\to\kappa_K^2/4$ as $\gamma\to0$.
\end{proof}
The bound is independent of model parameter count and step size under the fixed information channel; additional observations may change the feedback-noise covariance.

\begin{jremark}[Batch size and data]
Let each step average $b$ independent signals of noise $c$. Then
$c$ is replaced by $c/b$, and Theorem~3 gives $\Vnoise\Dlag\ge c/(4b(\lstar)^2)$.
Measured in samples instead of steps the lag cost is $\Dlag^{\mathrm{s}}=b\,\Dlag$, and
\[
 \Vnoise\Dlag^{\mathrm{s}}=b\,\Vnoise\Dlag\ge b\cdot\frac{c}{4b(\lstar)^2}
 =\frac{\kappa_K^2}{4}.
\]
The batch size cancels. For $n$ inputs processed jointly, the output lies in
$C_k\otimes\mathbb R^n$ with operator $L\otimes I_n$. Its eigenvalues are those of $L$,
so $\lstar$ is unchanged. The corresponding invariance of $\kappa_K$ requires in addition that the joint noise covariance act as $c$ on the chosen joint direction $e\otimes v$ (for instance block-diagonal noise with covariance $C$ in each input); without such a covariance assumption only $\lstar$ is asserted to be unchanged.
\end{jremark}

\begin{jproposition}
Let $\what=f(w)=\omega_{\mathrm b}+Jw$ with weights $w\in\mathbb R^p$,
$J\in\mathbb R^{N_k\times p}$ and $\omega_{\mathrm b}\in C_k$ fixed
(for example an SCNN layer that is linear in its shared weights).
SGD on the weights, $w_{t+1}=w_t-\eta J^\top g_t$, is a linear method with
$\Psi_s=\eta(I-\eta QL)^{s-1}Q$, $Q:=JJ^\top$.
Whenever $\Dlag<\infty$ for this method, Theorem~3 therefore holds with the same $\kappa_K$ for every $p$ and every form of weight sharing. If $J=0$, or more generally if the method cannot correct the direction $e$, then $\Dlag=\infty$ and the product inequality is not asserted (the product $\sqrt{\Vnoise}\sqrt{\Dlag}$ need not be defined when $\Vnoise=0$).
\end{jproposition}
The proof is in Appendix~A. So, under the finiteness condition $\Dlag<\infty$, architecture and weight sharing act as a preconditioner and
drop out of the bound. $Q$ is the neural tangent kernel~\citep{r10} of the layer. If the network cannot
correct the direction $e$, then $\Dlag=\infty$, which is exactly the excluded case. The form of the relation and the use of the Cauchy--Schwarz
inequality are those of Robertson's uncertainty relation~\citep{r18}; the constant comes from
the boundary value $x_0=e$, not from a commutator.

\section{A floor for every learner}
For the classical prediction-risk model let $t\in\mathbb N_0$, $0\le\alpha<2$, $\varsigma>0$, $\sdr>0$, $C=\varsigma^2 L^\alpha$ ($L^0=I$ including the kernel). Let $(\zeta_t)$ be i.i.d. $N(0,C)$, independently of the i.i.d. $\nu_t\sim N(0,I)$ in $\wstar_{t+1}=\wstar_t+\sdr\nu_t$. The initial target $\wstar_0$ is deterministic and known. The risk result also covers $L=0$ with only harmonic modes.

A \emph{learner} is any rule for which $\what_t$ is a measurable function of
$\what_0,g_0,\ldots,g_{t-1}$ and of independent randomness. The initialisation and private randomness
are jointly independent of the drift increments and observation noise.
This includes networks of any depth, activation, weight sharing and optimiser, as long as
information on the target reaches them only through (5). Let $Le_i=\lambda_i e_i$ be an orthonormal eigenbasis.

\begin{jtheorem}
For every learner and every subspace $U\subset C_k$ spanned by eigenvectors $e_i$, $i\in I$,
with projection $P_U$,
\[
 \liminf_{t\to\infty}\Ex\|P_U(\what_t-\wstar_t)\|^2\ge\sum_{i\in I}p_i,
\]
\[
 p_i=\tfrac12\Big(\sdr^2+\sqrt{\sdr^4+4\sdr^2\varsigma^2\lambda_i^{\alpha-2}}\Big)
 \quad(\lambda_i>0),\qquad p_i=\infty\quad(\lambda_i=0),
\]
and for $\lambda_i>0$
\begin{equation}
 \sdr\varsigma\lambda_i^{\alpha/2-1}\le p_i\le\sdr^2+\sdr\varsigma\lambda_i^{\alpha/2-1}.
 \tag{9}
\end{equation}
For $\lambda_i>0$, $i\in I$ (that is, on the positive-mode subspace spanned by $U$; if $U$ also contains harmonic modes the liminf is $+\infty$ and no finite equality is claimed), equality is attained by some learner. Risks are read in $[0,\infty]$: a learner whose output is not square-integrable has risk $+\infty$.
In fact at each integer $t\ge0$ the minimum over all admissible predictors is attained and equals $\sum_{i\in I}v_t(\lambda_i)$, where
\[
 v_t(0)=\sdr^2t,\qquad v_0(\lambda)=0,\qquad
 v_{t+1}(\lambda)=\sdr^2+\frac{v_t(\lambda)}{1+v_t(\lambda)\lambda^{2-\alpha}/\varsigma^2}
 \quad(\lambda>0).
\]
In particular, the harmonic contribution is exactly $\beta_k\sdr^2t$ to the minimum full prediction risk. If $L_k\ne0$, the stationary risk in the smallest positive eigenmode is at least $\sdr\varsigma\lambda_+^{\alpha/2-1}$. These statements concern output prediction error under the fixed feedback law, not training loss for arbitrary labels.
\end{jtheorem}
\begin{proof}
$\|P_U x\|^2=\sum_{i\in I}\langle e_i,x\rangle^2$, so it suffices to bound each
$\Ex\langle e_i,\what_t-\wstar_t\rangle^2$. Let $b_t=\langle e_i,\wstar_t-\wstar_0\rangle$.
As the learner knows $\what_t$, observing $g_t$ is the same as observing
$u_t=L\what_t-g_t=L\wstar_t-\zeta_t$. Given the private randomness and initialization, the records $(g_0,\ldots,g_{t-1})$ and $(u_0,\ldots,u_{t-1})$ generate the same information: inductively the past record determines $\hat\omega_r$, and $g_r=L\hat\omega_r-u_r$ is invertible in the new record. Thus the policy cannot change the available target observation. The components
$\langle e_j,u_t\rangle=\lambda_j\langle e_j,\wstar_t\rangle-\langle e_j,\zeta_t\rangle$
are independent for different $j$, because the coordinates of $\nu_t$ are independent and
$C$ is diagonal in $(e_j)$. So the conditional law of $b_t$ given all data is its law given
$(\langle e_i,u_r\rangle)_{r<t}$.

For any data-measurable prediction $a$, with $\mathcal F_t$ containing the observations before $t$ and independent private randomness,
\[
 \mathbb E[(b_t-a)^2\mid\mathcal F_t]
 =\operatorname{Var}(b_t\mid\mathcal F_t)
 +(\mathbb E[b_t\mid\mathcal F_t]-a)^2.
\]
This proves conditional-mean optimality. If $\lambda_i=0$, $\langle e_i,u_r\rangle=-\langle e_i,\zeta_r\rangle$ is independent of $b$; the exact minimum is $\operatorname{Var}b_t=\sdr^2 t$. Summing over the harmonic basis gives $\beta_k\sdr^2 t$.

If $\lambda_i>0$, the data are equivalent to $y_r=b_r+n_r$ with $n_r\sim N(0,q)$,
$q=\varsigma^2\lambda_i^\alpha/\lambda_i^2$. The conditional variance satisfies
$v_0=0$, $v_{t+1}=v_t q/(v_t+q)+\sdr^2$. At $t=0$ the known state has zero variance,
so $v_1=\sdr^2$ directly. For $t\ge1$, conditionally on the past the prediction law is $N(m_t,v_t)$ and the likelihood of $y_t$ is proportional to $\exp(-(y_t-b)^2/(2q))$. Completing the square gives
\[
 (b-m_t)^2/v_t+(y_t-b)^2/q
 =(1/v_t+1/q)(b-m_t^+)^2+\text{constant},
 \quad m_t^+=\frac{qm_t+v_ty_t}{q+v_t}.
\]
The posterior variance is $(1/v_t+1/q)^{-1}=v_tq/(v_t+q)$; the next independent increment adds $\sdr^2$. Thus $v_t$ is the exact finite-time positive-mode risk, whereas $p_i$ is its stationary limit, not a finite-time lower bound.
The map $v\mapsto q-q^2/(v+q)+\sdr^2$ is increasing and bounded by $q+\sdr^2$,
and $v_1=\sdr^2>v_0$, so $v_t$ increases to a limit $v$ with
$v(v+q)=vq+\sdr^2(v+q)$, i.e.\ $v^2-\sdr^2 v-\sdr^2 q=0$, whose positive root is $p_i$.
The error is at least $v_t$. This proves the bound; the conditional means attain it in all coordinates at once.

(9): with $a=\sdr^4$, $b=4\sdr^2 q$, use $\sqrt b\le\sqrt{a+b}\le\sqrt a+\sqrt b$:
$p_i\ge\frac12\sqrt{4\sdr^2 q}=\sdr\sqrt q$ and
$p_i\le\frac12(\sdr^2+\sdr^2+2\sdr\sqrt q)=\sdr^2+\sdr\sqrt q$,
and $\sqrt q=\varsigma\lambda_i^{\alpha/2-1}$.
\end{proof}

\begin{jexample}[Filling one face]
For edge cochains ($k=1$) the open triangle has
$(\beta_0,\beta_1)=(1,1)$, $\chi(K)=0$, $L_1$-spectrum $\{0,3,3\}$;
filling the face gives $(\beta_0,\beta_1,\beta_2)=(1,0,0)$,
$\chi(K)=1$, spectrum $\{3,3,3\}$.  By Theorem~4,
\[
 E_1^{\mathrm{open}}(t)=\sdr^2t+2v_t(3),\qquad
 E_1^{\mathrm{filled}}(t)=3v_t(3)\longrightarrow 3p(3),
\]
where $p(\lambda)$ is the stationary floor of a positive mode.
Filling improves no positive mode and does not move
$\lambda_+^{(1)}=3$; it converts the invisible harmonic direction
into a third visible mode.  At the Section~6 parameters
($\alpha=0$, $\varsigma=1$, $\sdr=0.05$), $p(3)\approx0.0180$,
$E_1^{\mathrm{open}}(300)\approx0.786$ against
$E_1^{\mathrm{filled}}(300)\approx0.0539$ (factor $\approx14.6$),
and $\sdr^2t$ alone exceeds $3p(3)$ once $t\gtrsim21.6$.  Such
redesign changes the regime, not the gap.
\end{jexample}

\subsection{The uncertainty relation for every learner}
For a nonlinear learner (7) is not defined. We use instead what the two numbers mean.

\begin{jdefinition}
Let $\zeta_t$ be Gaussian and Assumption~1 hold. A learner has the \emph{noise--lag pair}
$(\Vnoise,\Dlag)\in[0,\infty)^2$ if, for every $\sdr>0$ and the target moving along $e$
with step variance $\sdr^2$,
\begin{equation}
 \limsup_{t\to\infty}\Ex\|\Pi^\perp(\what_t-\wstar_t)\|^2
 \le\Vnoise+\sdr^2\,\Dlag.
 \tag{10}
\end{equation}
The learner is fixed; it is not retuned when $\sdr$ changes. Drift increments along $e$ are independent standard Gaussian scalars multiplied by $\sdr$, independent of feedback noise and private randomness. The initial target $\wstar_0$ is deterministic and known to the learner, the target moves only along $e$, $\wstar_t=\wstar_0+b_te$ with $b_0=0$, so all coordinates other than $e$ are fixed and known; the initialisation $\what_0$ is part of the fixed rule. A pair is not unique: any larger $(\Vnoise',\Dlag')$ with $\Vnoise'\ge\Vnoise$, $\Dlag'\ge\Dlag$ is also a pair, and the inequality below holds for every pair; attainment of the frontier (7a) is a statement about the minimal pair of the attaining filter, initialised at the known target.
\end{jdefinition}

\begin{jlemma}
A linear method with finite $\Vnoise$ and $\Dlag$ in (7) and
$\mathbb E\|\Pi^\perp\Lambda_t(\what_0-\wstar_0)\|^2\to0$ has the pair $(\Vnoise,\Dlag)$, with equality in (10).
\end{jlemma}
The proof is in Appendix~A.

\begin{jtheorem}
Every learner with a noise--lag pair, linear or not, satisfies
$\sqrt{\Vnoise}\sqrt{\Dlag}\ge\tfrac12\kappa_K$. Moreover $\mathcal D\ge1$, and the exact frontier (7a) holds under this fixed-rule, uniform-in-drift hypothesis.
\end{jtheorem}
\begin{proof}
The proof of Theorem~4 for the single coordinate $e$ uses only $Le=\lstar e$, $Ce=ce$ and
the drift of that coordinate. With $q=\kappa_K^2$ it gives the lower bound $p>\sdr\kappa_K$
also when the target moves along $e$ only. By (10), for every $s:=\sdr>0$,
\begin{equation}
 \Vnoise+s^2\Dlag\ \ge\ s\,\kappa_K .
 \tag{11}
\end{equation}
$\Dlag>0$: if $\Dlag=0$, then $\Vnoise\ge s\kappa_K$ for all $s$, impossible for finite $\Vnoise$.
$\Vnoise>0$: if $\Vnoise=0$, then $s\Dlag\ge\kappa_K$ for all $s>0$, impossible as $s\to0$.
Now take $s=\sqrt{\Vnoise/\Dlag}$ in (11):
\[
 \Vnoise+\frac{\Vnoise}{\Dlag}\Dlag=2\Vnoise\ \ge\ \sqrt{\frac{\Vnoise}{\Dlag}}\,\kappa_K.
\]
Multiply by $\frac12\sqrt{\Dlag/\Vnoise}$: $\sqrt{\Vnoise\Dlag}\ge\frac12\kappa_K$.

For the sharper statement, let $q=\kappa_K^2$ and $z=\sdr^2$. The full positive-root lower bound in Theorem 4 gives
\[
 \mathcal V\ge \frac{z+\sqrt{z^2+4qz}}{2}-z\mathcal D
 \qquad\text{for every }z>0.
\]
Since the first term is at least $z$, finite $\mathcal V$ implies $\mathcal D\ge1$. If $\mathcal D=1$, the right side equals
$2qz/(\sqrt{z^2+4qz}+z)$, which tends to $q$ as $z\to\infty$. If $\mathcal D>1$, put $A=2\mathcal D-1>1$ and $y=z+2q$. The right side becomes
\[
 Aq+\tfrac12(\sqrt{y^2-4q^2}-Ay),\qquad y>2q.
\]
Its derivative in $y$ is $\tfrac12(y/\sqrt{y^2-4q^2}-A)$; the second derivative is $-2q^2/(y^2-4q^2)^{3/2}<0$. It is maximized at $y=2q A/\sqrt{A^2-1}$, where its value is $q(A-\sqrt{A^2-1})$. Since $A-\sqrt{A^2-1}=2\mathcal D-1-2\sqrt{\mathcal D(\mathcal D-1)}=(\sqrt{\mathcal D}-\sqrt{\mathcal D-1})^2$, (7a) follows. The single-mode fixed linear filter of Theorem 3, initialized at the known target, attains the frontier for this scalar-drift experiment by Lemma 1.
\end{proof}

\subsection{A local rule nearly attains the floor}
Plain gradient descent $\what_{t+1}=\what_t-\eta g_t$ is a local rule: each simplex uses only its faces and cofaces.

\begin{jtheorem}
Let $\alpha=0$, let the initialization be deterministic or square-integrable and independent of increments and noise, and let $\eta=\sdr/\varsigma$ with $0<\eta\lambda_{\max}\le1$. In every mode
with $\lambda_i>0$ the steady error $v_i$ of plain gradient descent satisfies
\[
 1\le\frac{v_i}{p_i}=R(\eta\lambda_i)\le R(1)=\frac4{1+\sqrt5}<1.237,\qquad
 R(x)=\frac4{(2-x)(x+\sqrt{x^2+4})},
\]
and $R(x)\to1$ as $x\to0$.
\end{jtheorem}
\begin{proof}
Let $x_t=\langle e_i,\what_t-\wstar_t\rangle$, $\lambda=\lambda_i$. Then
$x_{t+1}=(1-\eta\lambda)x_t-\eta\langle e_i,\zeta_t\rangle-\sdr\langle e_i,\nu_t\rangle$.
The three terms are independent, $|1-\eta\lambda|<1$, so the variance converges to the solution of
$v=(1-\eta\lambda)^2v+\eta^2\varsigma^2+\sdr^2$:
\begin{equation}
 v=\frac{\eta^2\varsigma^2+\sdr^2}{1-(1-\eta\lambda)^2}
  =\frac{\eta^2\varsigma^2+\sdr^2}{\eta\lambda(2-\eta\lambda)}.
 \tag{12}
\end{equation}

The mean tends to $0$. With $\eta=\sdr/\varsigma$ and $x=\eta\lambda$:
$v=2\sdr^2/(x(2-x))$. Since $\varsigma=\sdr/\eta$,
$\varsigma^2/\lambda^2=\sdr^2/x^2$ and
$p=\frac12(\sdr^2+\sdr^2\sqrt{1+4/x^2})
=\frac{\sdr^2}{2x}(x+\sqrt{x^2+4})$. Hence
\[
 \frac{v}{p}=\frac{2\sdr^2}{x(2-x)}\cdot
 \frac{2x}{\sdr^2(x+\sqrt{x^2+4})}=R(x).
\]
Let $h(x)=(2-x)(x+\rho)$, $\rho=\sqrt{x^2+4}$, $\rho'=x/\rho$. Then
\[
 h'(x)=-(x+\rho)+(2-x)\Big(1+\frac{x}{\rho}\Big)
 =(x+\rho)\Big(\frac{2-x}{\rho}-1\Big)<0\qquad(0<x\le1),
\]
because $\rho>2>2-x$. So $R=4/h$ is increasing on $(0,1]$, with $R(0^+)=4/(2\cdot2)=1$
and $R(1)=4/(1+\sqrt5)$.
\end{proof}
One common step size serves the positive modes when the spectral-norm stability condition holds. No mode-specific tuning is required. The constant $4/(1+\sqrt5)$ is sharp for the prescribed step size $\eta=\sdr/\varsigma$ (it is the value at $\eta\lambda=1$, and $R$ is increasing), but it is not the minimax constant over common step sizes. For example, with $\eta=\frac23\sdr/\varsigma$, $s:=\lambda\varsigma/\sdr$ and $\eta\lambda=2s/3\le1$, direct substitution in (12) gives
\[
 \frac{v}{p}=\frac{13}{2(3-s)\big(s+\sqrt{s^2+4}\big)}\le\frac{13}{12},
\]
since $(3-s)\big(s+\sqrt{s^2+4}\big)\ge6$ for $0\le s\le3/2$: indeed $\sqrt{s^2+4}\ge( s^2-3s+6)/(3-s)$ because both sides are positive and $(s^2+4)(3-s)^2-(s^2-3s+6)^2=2s(3-2s)\ge0$. We keep the prescribed step size because it needs no spectral information beyond the stability condition.

\begin{jexample}[Closing the gap: cycle against path]
For the cycle $C_n$ and path $P_n$ on $n$ vertices at $k=1$,
$(\beta_0,\beta_1)=(1,1)$, $\chi(C_n)=0$ and
$(\beta_0,\beta_1)=(1,0)$, $\chi(P_n)=1$.  The $L_0$-spectra are
$2-2\cos(2\pi j/n)$ and $2-2\cos(\pi j/n)$; $L_1$ has the same
positive spectrum, plus one zero for $C_n$.  Thus
$\lambda_+^{(1)}(C_n)=4\sin^2(\pi/n)\sim4\pi^2/n^2$ while
$\lambda_+^{(1)}(P_n)=4\sin^2(\pi/2n)\sim\pi^2/n^2$: cutting one
edge removes the harmonic term but quarters the gap.  For
$\alpha=0$, $p(\lambda)=\sdr\varsigma/\lambda+O(1)$ on
$\lambda\le4$, and $\sum_{\lambda>0}\lambda^{-1}=(n^2-1)/12$
($C_n$), $(n^2-1)/6$ ($P_n$) give stationary floors
$\Phi_1(C_n)\sim\sdr\varsigma n^2/12$,
$\Phi_1(P_n)\sim\sdr\varsigma n^2/6$, the path's worst mode costing
$\sim\sdr\varsigma n^2/\pi^2$, four times the cycle's (in general
$p(\lambda_+^{(1)})\asymp n^{2-\alpha}$).  These stationary floors
are not a finite-time crossover: at $n=30$ with the Section~6
parameters $\Phi_1\approx3.78$ ($C_{30}$) and $7.53$ ($P_{30}$),
yet $E_1(300)\approx3.55$ and $3.17$ respectively, the path already
smaller, since $v_t(\lambda)$ reaches $p(\lambda)$ only on the
timescale $\varsigma/(2\sdr\lambda)$ ($\approx913$ steps for
$\lambda_+^{(1)}(P_{30})$).  The large floor is not an optimizer failure
($R(\eta\lambda_+^{(1)})\to1$ in Theorem~6).
\end{jexample}

\section{The index law of learning}
So far each order $k$ was treated alone. Now let the same complex learn relations of all orders $k=0,\ldots,\dim K$, with the same $\sdr$, $\varsigma$ and $\alpha$, each order from its own signal (5) with $L=L_k$. Let $E_k(t)$ be the least mean-square error $\Ex\|\what_t-\omega_t^*\|^2$ at time $t$ over all learners of order $k$ with $\omega_0^*$ known.

\begin{jlemma}
For $\mu>0$ let $V_k^\mu=\ker(L_k-\mu)$. Then $\sum_k(-1)^k\dim V_k^\mu=0$.
\end{jlemma}
\begin{proof}
From $B_{k-1}B_k=0$ and $B_k B_{k+1}=0$, $L_{k-1}B_k=B_k B_k^\top B_k=B_kL_k$. So $B_k$ maps $V_k^\mu$ to $V_{k-1}^\mu$. In the same way $B_{k+1}^\top L_k=B_{k+1}^\top B_{k+1}B_{k+1}^\top=L_{k+1}B_{k+1}^\top$, so $B_{k+1}^\top$ maps $V_k^\mu$ to $V_{k+1}^\mu$. The sequence $\cdots\to V_{k+1}^\mu\to V_k^\mu\to V_{k-1}^\mu\to\cdots$ with the maps $B$ is exact: if $v\in V_k^\mu$ and $B_kv=0$, then $\mu v=L_kv=B_{k+1}B_{k+1}^\top v$, so $v=B_{k+1}(\mu^{-1}B_{k+1}^\top v)$ with $\mu^{-1}B_{k+1}^\top v\in V_{k+1}^\mu$; the other inclusion is $B_k B_{k+1}=0$. With $r_k=\operatorname{rank}(B_k|_{V_k^\mu})$, exactness gives $\dim V_k^\mu=r_k+r_{k+1}$, and $\sum_k(-1)^k(r_k+r_{k+1})=0$, because $r_0=0=r_{\dim K+1}$.
\end{proof}

\begin{jtheorem}[Index law]
For every finite simplicial complex $K$ and integer $t\ge0$, with the same drift and noise parameters in all degrees and separate feedback as above,
\[
 \sum_k(-1)^k E_k(t)=\chi(K)\,\sdr^2\,t.
\]
More generally, if for all orders the error is $E_k(t)=\sum_i\phi_t(\lambda_i^{(k)})$ with one function $\phi_t$ of the eigenvalue, then $\sum_k(-1)^kE_k(t)=\chi(K)\,\phi_t(0)$.
\end{jtheorem}
\begin{proof}
\emph{General statement.} Group the eigenvalues:
\[
 \sum_k(-1)^k E_k(t)=\sum_{\mu>0}\phi_t(\mu)\sum_k(-1)^k\dim V_k^\mu
 +\phi_t(0)\sum_k(-1)^k\beta_k=0+\phi_t(0)\,\chi(K),
\]
by Lemma 2 and the Euler--Poincar\'e formula $\sum_k(-1)^k\beta_k=\chi(K)$.

\emph{Optimal learners.} By the proof of Theorem 4 the coordinates $\langle e_i,\what_t-\omega_t^*\rangle$ can be treated one by one, and the conditional means attain all minima at once. For $\lambda_i>0$ the minimum is $v_t$ with $v_0=0$, $v_{t+1}=v_t q/(v_t+q)+\sdr^2$, $q=\varsigma^2\lambda_i^{\alpha-2}$, a function of $\lambda_i$ and $t$ only. For $\lambda_i=0$ the data are independent of $b_t$, and the minimum is $\operatorname{Var} b_t=\sdr^2 t$. So the general statement applies with $\phi_t(0)=\sdr^2 t$.
\end{proof}

The dependence on the positive spectrum cancels in the alternating sum, not in the individual errors. The converse implication is false: if degrees of opposite parity exist, add a deterministic bias vector of squared norm $B>0$ to the conditional-mean predictor in one even and one odd degree. Conditional-mean orthogonality gives excess risk exactly $B$ in each degree, so the alternating sum is unchanged for arbitrary $B$. Numerical agreement with the index alone is therefore not evidence of near-optimal tracking; individual degree risks must be assessed against their finite-time oracle. Three consequences:

\begin{jcorollary}
\textup{(a) Balance of floors.} The steady non-harmonic floors $\Phi_k=\sum_{\lambda_i^{(k)}>0}p(\lambda_i^{(k)})$ satisfy $\sum_{k\ \mathrm{even}}\Phi_k=\sum_{k\ \mathrm{odd}}\Phi_k$. In a complex of dimension 2, edges carry as much irreducible error as nodes and triangles together.

\textup{(b) Local learning.} Let every order run plain gradient descent with the same step size $\eta$ (no stability assumption is needed for this finite-time identity; the essential hypothesis is the initialisation) from $\what_0=\omega_0^*$. Then $\sum_k(-1)^k E_k^{\mathrm{GD}}(t)=\chi(K)\,(\sdr^2+\eta^2\varsigma^2\delta_{\alpha0})\,t$.

\textup{(c) No free redesign.} Two complexes with the same Euler characteristic have the same alternating sum of optimal errors at every time.
\end{jcorollary}
\begin{proof}
(a) Lemma 2 with $\phi=p$ on $\mu>0$. (b) In a mode, $x_{t+1}=(1-\eta\lambda)x_t-\eta\zeta-\sdr\,\nu$ with $\operatorname{Var}\zeta=\varsigma^2\lambda^\alpha$ ($=\varsigma^2\delta_{\alpha0}$ for $\lambda=0$). The variance is a function of $\lambda$ and $t$, and at $\lambda=0$ it grows by $\eta^2\varsigma^2\delta_{\alpha0}+\sdr^2$ per step. (c) is immediate.
\end{proof}

Table~\ref{tab:complexes} collects the Section~6 complexes, with
$C_n$ and $P_n$ added, at $k=1$.  Note rows 3--4: filling a volume
leaves the $L_1$-spectrum and edge floor unchanged, moving only
$\beta_2$ and $\chi(K)$.

\begin{table}[H]
\centering
\footnotesize
\resizebox{\linewidth}{!}{%
\begin{tabular}{@{}lcccccc@{}}
\toprule
Complex & $(\beta_0,\beta_1,\beta_2)$ & $\chi(K)$ & $\lambda_+^{(1)}$
& harmonic term & $\Phi_1$ & $\Phi_1$ (num.)\\
\midrule
Open triangle & $(1,1,-)$ & $0$ & $3$ & $\sdr^2t$
& $2p(3)$ & $0.0359$\\
Filled triangle & $(1,0,0)$ & $1$ & $3$ & $0$
& $3p(3)$ & $0.0539$\\
Tetrahedral boundary (sphere) & $(1,0,1)$ & $2$ & $4$ & $0$
& $6p(4)$ & $0.0829$\\
Solid tetrahedron & $(1,0,0)$ & $1$ & $4$ & $0$
& $6p(4)$ & $0.0829$\\
Two loops at a vertex & $(1,2,-)$ & $-1$ & $1$ & $2\sdr^2t$
& $p(1)+2p(3)+p(5)$ & $0.0985$\\
Cycle $C_n$ & $(1,1,-)$ & $0$ & $4\sin^2(\pi/n)$ & $\sdr^2t$
& $\sim\sdr\varsigma n^2/12$ & $3.783^\dagger$\\
Path $P_n$ & $(1,0,-)$ & $1$ & $4\sin^2(\pi/2n)$ & $0$
& $\sim\sdr\varsigma n^2/6$ & $7.529^\dagger$\\
\bottomrule
\end{tabular}}
\caption{Finite-complex floors at $k=1$:
$\Phi_1=\sum_{\lambda>0}p(\lambda)$ (not the Section~8 trace
density), harmonic term $\beta_1\sdr^2t$. Numerics: $\alpha=0$,
$\varsigma=1$, $\sdr=0.05$; $^\dagger n=30$.}
\label{tab:complexes}
\end{table}

\begin{jexample}[Buying one circulation observation]
Enlarging the channel changes $E_1$, hence the alternating sum.
For the open triangle add at each $r<t$ one circulation observation
$y_r=\langle h,\omega_r^*\rangle+\xi_r$, $h$ a unit harmonic edge
cochain, $\xi_r\sim N(0,\tau^2)$ independent.  Outside Theorem~4,
but the harmonic coordinate is a scalar random walk (step variance
$\sdr^2$) observed with noise variance $\tau^2$, so its contribution
is capped at $\tfrac12(\sdr^2+\sqrt{\sdr^4+4\sdr^2\tau^2})$ instead
of $\sdr^2t$.  At the Section~6 parameters with $\tau=1$ the total
stationary edge risk is $\approx0.0872$, against
$E_1^{\mathrm{open}}(300)\approx0.786$ unbought and
$3p(3)\approx0.0539$ filled: one noisy circulation measurement
bounds the risk but is worse than filling the face.  Break-even is
$\tau=\varsigma/3$ ($q=\tau^2=\varsigma^2/9$ reproduces $p(3)$);
as $\tau\to0$ the cap tends to $\sdr^2$, not $0$, strict causality
leaving the last increment unseen.   One measurement buys one harmonic
direction: for the two loops ($\beta_1=2$) it still leaves
$E_1(t)=\sdr^2t+O(1)$, so $\beta_1$ independent finite-variance
measurements are necessary and sufficient to cap the harmonic term.
\end{jexample}

\section{Reproducible finite-complex checks}
Five oriented complexes were constructed from their maximal
simplices (Table~\ref{tab:complexes}); incidences satisfy
$B_k B_{k+1}=0$ exactly. We compare Theorem 4 finite-time variance
with a local tied-weight Hodge update
$\hat x_{t+1}=\hat x_t-\eta g_t$ (linear, not a trained nonlinear
SCNN) and the exact eigenbasis predictor, both from the known zero
target with paired noise. Parameters: $\alpha=0$, $\varsigma=1$,
$\sigma_{\mathrm{dr}}=0.05$, $\eta=0.05$, $T=300$, 4000 replicates
per degree.

\begin{figure}[H]
\centering
\includegraphics[width=0.92\linewidth]{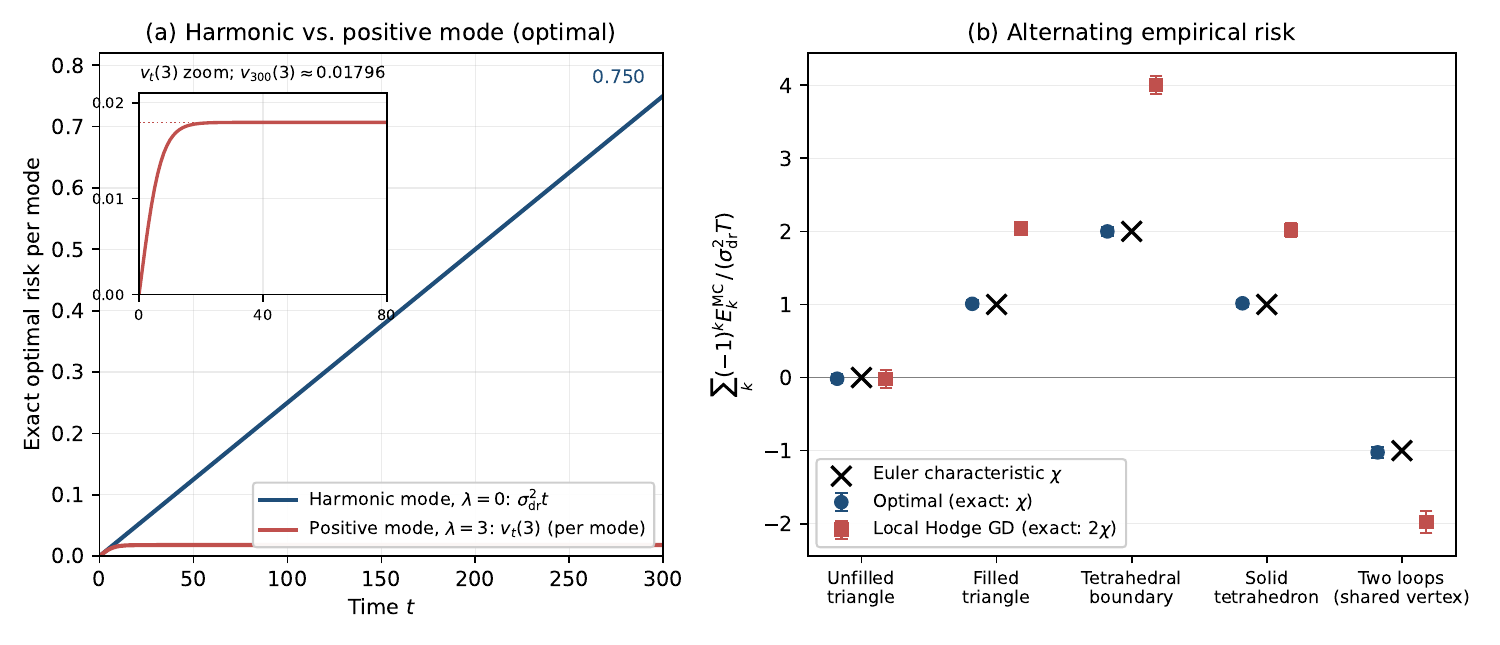}
\caption{Left: exact optimal harmonic-mode risk for the unfilled triangle and exact positive-mode risk per mode after filling the triangle ($\lambda=3$, multiplicity $3$ in degree $1$, so the degree-$1$ positive-mode total is three times the curve). Right: normalized alternating empirical risk $\sum_k(-1)^kE_k^{\mathrm{MC}}/(\sigma_{\mathrm{dr}}^2T)$ and Euler characteristic $\chi$ on five explicitly constructed complexes, for the optimal predictor (exact value $\chi$) and the local Hodge update (exact value $2\chi$ at these parameters, since $(\sigma_{\mathrm{dr}}^2+\eta^2\varsigma^2)/\sigma_{\mathrm{dr}}^2=2$). Bars are two Monte Carlo standard errors, not simultaneous confidence intervals.}
\label{fig:verified}
\end{figure}
The exact finite-time risk identities for the optimal Gaussian predictor and local Hodge update agree with the theoretical alternating sums to absolute tolerance $10^{-10}$ on all five complexes. Across 14 degree-level results, the largest absolute standardized discrepancies between Monte Carlo estimates and their respective exact risks were 2.523 and 2.686 standard errors, respectively (both at the filled triangle in degree $2$). These are descriptive numerical checks, not simultaneous tests. The finite-time comparison uses $v_T$, not $p$. The accompanying script \texttt{reproduce\_\allowbreak verified\_\allowbreak modes.py} (fixed seed 20261230) produces the summary data \texttt{results.csv} and the figure from scratch; re-running it reproduces the CSV exactly.

At time 300 the open triangle's harmonic risk is $0.75$, against
$0.01796$ per positive mode after filling (Example~1). This
illustrates a nullspace obstruction and a positive-spectrum floor, not
superiority of a trained architecture.

Varying one ingredient at a time in a single eigenmode ($\lambda=3$
unless stated; Table~\ref{tab:p1}), the optimal risk tracks Theorem~4
as $\alpha$ runs over $\{0,\tfrac12,1,\tfrac32\}$ ($v_T$: $0.0180$ to
$0.0393$) and $\sdr$ over $\{0.01,0.05,0.25\}$ (all $|z|\le1.1$), and
gradient descent at $\eta=\sdr/\varsigma$ matches $R(\eta\lambda)$ of
Theorem~6, while step sizes $5\times$ off prescription inflate the
ratio to $2.4$--$2.8$. On
cycles $C_n$, $p(\lambda_+)$ grows from $0.13$ ($n=10$) to $8.1$
($n=80$) but $v_T$ saturates near $\sdr^2T=0.75$: the stationary floor
is a long-horizon statement. The departures price the assumptions:
under Student-$t_3$ noise of equal variance the Bayes filter attains
$0.78$ of the Gaussian $v_T$, so $p$ is a Gaussian-channel quantity,
not a variance-only one; under AR(1) drift ($\rho=0.9$) even the true
optimum is $2.0\times$ the i.i.d.\ floor; and degree-dependent $\sdr$
moves the alternating sum off $\chi\sdr^2T$, as the index law's
common-parameter hypothesis requires. A grid-Bayes adaptive filter
recovers the oracle risk to $4\%$ without knowing $\sdr,\varsigma$,
and a nonlinear tanh-clipped update (not a trained SCNN) stays above
the harmonic and positive-mode floors, as Theorem~4 requires.

\begin{table}[H]
\centering\footnotesize
\begin{tabular}{lccc}
\toprule
Check ($\lambda=3$ unless stated) & Prediction & Monte Carlo $\pm$ SE
& Ratio \\
\midrule
Optimal, $\alpha=1.5$ & $v_T=0.03926$ & $0.03948\pm0.00086$ & $1.005$ \\
GD steady ratio, $\eta=\sdr/\varsigma$ & $R(0.15)=1.0030$ &
$1.0032\pm0.0014$ & --- \\
GD steady ratio, $\lambda=20$, $\eta\lambda=1$ & $R(1)=1.2361$ &
$1.2356\pm0.0007$ & --- \\
GD steady ratio, $\eta=0.01$ (off prescription) & $2.4490$ &
$2.4407\pm0.0079$ & --- \\
$t_3$ noise, Bayes filter & $v_T=0.01796$ (Gaussian) &
$0.01398\pm0.00045$ & $0.778$ \\
AR(1) drift $\rho=0.9$, i.i.d.-designed & $p=0.01796$ (i.i.d.) &
$0.08485\pm0.00189$ & $4.72$ \\
Degree-dependent $\sdr$, alternating sum & $0.6878$ (exact) &
$0.6914\pm0.0175$ & $1.005$ \\
Adaptive, $\sdr,\varsigma$ unknown & $v_T=0.01796$ (oracle) &
$0.01869\pm0.00042$ & $1.041$ \\
Fixed gain, $\sdr$ overestimated $10\times$ & $v_T=0.01796$ (oracle) &
$0.06888\pm0.00155$ & $3.83$ \\
Tanh-clipped update, harmonic $\lambda=0$ & $\sdr^2T=0.7500$ &
$1.0464\pm0.0236$ & $1.395$ \\
\bottomrule
\end{tabular}
\caption{Baseline as in the text; 4000 replicates ($t_3$ and GD rows:
2000). SEs are across replicates, not simultaneous intervals.
\texttt{experiment\_p1.py} (seed 20261231) reproduces the table and
full CSV.}
\label{tab:p1}
\end{table}

\section{Learners without symmetry}

We now examine families of finite complexes without assuming translation symmetry. The only property that we use is that the wiring is made of integers:
the entries of $B_k$ are $0,\pm1$. (All statements from here on that start from $L_k$ hold for finite
cell complexes with integer boundary matrices.)

Recall $v_t=v_t(\lambda)$ from the proof of Theorem 4: $v_0=0$ and
$v_{t+1}=v_tq/(v_t+q)+\sigma_{\mathrm{dr}}^2$ with
$q=\varsigma^2\lambda^{\alpha-2}$ for $\lambda>0$, and $v_t(0)=\sigma_{\mathrm{dr}}^2t$.
So $E_k(t)=\sum_i v_t(\lambda_i^{(k)})$. For $\lambda>0$, $v_t$ increases to
$p(\lambda)$, and $v_tq/(v_t+q)\le v_t$ gives $v_t\le\sigma_{\mathrm{dr}}^2t$. Hence
\begin{equation}
  0\le v_t(\lambda)\le \min\{\sigma_{\mathrm{dr}}^2t,\ p(\lambda)\}
  \qquad(\lambda>0).
  \tag{13}
\end{equation}

\begin{jlemma}[Integrality]
Let $M$ be a symmetric positive semidefinite $N\times N$ matrix with
integer entries and $\|M\|\le\Lambda$, $\Lambda\ge1$. For $0<\varepsilon<1$ the number
$n(\varepsilon)$ of eigenvalues in $(0,\varepsilon]$ satisfies
\[
  \frac{n(\varepsilon)}{N}\le\frac{\log\Lambda}{\log(1/\varepsilon)}.
\]
\end{jlemma}
\begin{proof}
Let $\lambda_1,\ldots,\lambda_r$ be the non-zero eigenvalues. If $r=0$ nothing is to be shown.
The polynomial $\det(xI-M)=x^{N-r}\prod_{i\le r}(x-\lambda_i)$ has integer coefficients,
and its coefficient at $x^{N-r}$ is $(-1)^r\prod_i\lambda_i\ne0$.
So $\prod_i\lambda_i\ge1$. On the other hand
$\prod_i\lambda_i\le\varepsilon^{n(\varepsilon)}\Lambda^{r-n(\varepsilon)}
\le\varepsilon^{n(\varepsilon)}\Lambda^N$.
Taking logarithms, $0\le -n(\varepsilon)\log(1/\varepsilon)+N\log\Lambda$.
\end{proof}

This argument is the heart of L\"uck's approximation theorem~\citep{r14}. Here it gives
a statement on learning that holds for every complex.

\begin{jtheorem}[Uniform estimate under a common spectral-norm bound]
Let $K$ be a finite complex with integral incidences and $N_k>0$, the number of its $k$-simplices,
$\Lambda\ge1$ with $\|L_k\|\le\Lambda$. For all integers $t\ge2$
\begin{equation}
  0\ \le\ \frac{E_k(t)}{N_k\,\sigma_{\mathrm{dr}}^2\,t}-\frac{\beta_k}{N_k}
  \ \le\ r(t):=(2-\alpha)\frac{\log\Lambda}{\log t}
    +\frac{1}{t}+\frac{\varsigma}{\sigma_{\mathrm{dr}}}\,t^{-1/2}.
  \tag{14}
\end{equation}
For plain gradient descent with $\alpha=0$, $0<\eta\Lambda\le1$, $\hat\omega_0=\omega_0^*$,
and $u:=\sigma_{\mathrm{dr}}^2+\eta^2\varsigma^2$,
\begin{equation}
  0\ \le\ \frac{E_k^{\mathrm{GD}}(t)}{N_k\,u\,t}-\frac{\beta_k}{N_k}
  \ \le\ \frac{2\log\Lambda}{\log t}+\frac{1}{\eta\sqrt t}.
  \tag{15}
\end{equation}
\end{jtheorem}
\begin{proof}
$E_k(t)=\beta_k\sigma_{\mathrm{dr}}^2t+\sum_{\lambda_i>0}v_t(\lambda_i)$, which gives
the lower bound. Put $\varepsilon:=t^{-1/(2-\alpha)}\in(0,1)$. By Lemma 3 at most
$N_k\log\Lambda/\log(1/\varepsilon)=N_k(2-\alpha)\log\Lambda/\log t$ eigenvalues
lie in $(0,\varepsilon]$; each contributes at most $\sigma_{\mathrm{dr}}^2t$ by (13).
For $\lambda_i>\varepsilon$, since $p$ is decreasing, (13) and (9) give
\[
 v_t(\lambda_i)\le p(\varepsilon)\le \sigma_{\mathrm{dr}}^2
 +\sigma_{\mathrm{dr}}\varsigma\,\varepsilon^{-(2-\alpha)/2}
 =\sigma_{\mathrm{dr}}^2+\sigma_{\mathrm{dr}}\varsigma\,t^{1/2},
\]
and there are at most $N_k$ of them. Add and divide by $N_k\sigma_{\mathrm{dr}}^2t$.

For gradient descent the variance in a mode is $u\sum_{j<t}(1-\eta\lambda)^{2j}$ by the
recursion in the proof of Theorem 6. It equals $ut$ for $\lambda=0$ and is at most $ut$
always. For $\lambda>0$ it is at most
$u/(1-(1-\eta\lambda)^2)=u/(\eta\lambda(2-\eta\lambda))\le u/(\eta\lambda)$,
as $\eta\lambda\le1$. Take $\varepsilon=t^{-1/2}$: the eigenvalues in $(0,\varepsilon]$
contribute at most $ut\cdot N_k\cdot 2\log\Lambda/\log t$, the others at most
$N_ku\,t^{1/2}/\eta$.
\end{proof}

The displayed bound does not contain $N_k$ when the spectral-norm bound is fixed. For complexes with a bounded number of cofaces per
simplex $\Lambda$ is bounded too: if every $k$-simplex has at most $c_{k+1}$ cofaces and
every $(k-1)$-simplex at most $c_k$, then
\begin{equation}
 \|L_k\|=\max(\|B_k\|^2,\|B_{k+1}\|^2)
 \le \max\big((k+1)c_k,(k+2)c_{k+1}\big),
 \tag{16}
\end{equation}
with the convention $c_0=0$ when $k=0$ (so the first term is absent), because $B_k^\top B_k$ and $B_{k+1}B_{k+1}^\top$ have product 0, and $\|B\|^2$ is at most
the largest absolute row sum of $B$ times the largest absolute column sum. Thus the normalized bound is uniform for families with a common coface bound and fixed stochastic parameters. It concerns expected optimal risk, not empirical sampling error.

\begin{jdefinition}
A sequence $K_m$ of finite complexes with uniformly bounded numbers of cofaces
\emph{converges locally in order $k$} if for every $R$ and every finite rooted complex $T$
the fraction of $k$-simplices of $K_m$ whose $R$-ball is isomorphic to $T$ by a rooted, dimension-preserving isomorphism (the root $k$-simplex maps to the root, and simplices of each order map to simplices of the same order) converges as
$m\to\infty$. (The $R$-ball of $\sigma$ consists of all simplices, with their faces, that
are reached from $\sigma$ in at most $R$ steps to a face or coface.)
\end{jdefinition}

So the learners look alike locally, on average; nothing is assumed on large scales. This is
Benjamini--Schramm convergence, in the version for complexes due to \citet{r7}.

\begin{jtheorem}[Local statistics determine errors]
Let $K_m$ converge locally in order $k$, with $N_k(K_m)>0$ and uniformly bounded coface counts. Then the limits
\[
 e_k(t):=\lim_{m\to\infty}\frac{E_k(K_m,t)}{N_k(K_m)}
 \quad(t\ge0),\qquad
 b_k:=\lim_{m\to\infty}\frac{\beta_k(K_m)}{N_k(K_m)}
\]
exist, and $b_k=\lim_{t\to\infty}e_k(t)/(\sigma_{\mathrm{dr}}^2t)$.
\end{jtheorem}
\begin{proof}
By (16), $\|L_k(K_m)\|\le\Lambda$ for all $m$. Let $\mu_m$ be the probability measure on
$[0,\Lambda]$ with mass $1/N_k$ at each eigenvalue.

\emph{Moments converge.} $\int\lambda^j d\mu_m=N_k^{-1}\sum_\sigma (L_k^j)_{\sigma\sigma}$.
The number $(L_k^j)_{\sigma\sigma}$ is a sum over closed walks
$\sigma=\sigma_0,\sigma_1,\ldots,\sigma_j=\sigma$ whose consecutive members are equal
or share a face or a coface. It is determined by the $R$-ball of $\sigma$ with $R=2j+2$: each step of the walk moves from a $k$-simplex to one sharing a face or a coface, hence at most two steps in the face--coface graph, so after $j$ steps the walk has travelled at most $2j$ such steps from $\sigma$, and the extra margin $2$ covers the faces and cofaces of the simplices visited, which are all the data entering the entries of $L_k$ along the walk. The rooted, dimension-preserving isomorphism type of the $R$-ball therefore determines $(L_k^j)_{\sigma\sigma}$, independently of orientations, as noted next.
It does not depend on orientations: reversing $k$-simplices replaces $L_k$ by $SL_kS$
with $S=\operatorname{diag}(\pm1)$, whose powers have the same diagonal, and reversing
simplices of order $k\pm1$ changes signs of rows of $B_k$ or of columns of $B_{k+1}$,
which leaves $L_k$ unchanged. As cofaces are bounded in number, only finitely many
isomorphism types $T$ of $R$-balls occur. So the moment is a finite sum over $T$ of
(value on $T$) $\times$ (fraction of $T$), and it converges.

\emph{Errors converge.} For fixed $t$, $\lambda\mapsto v_t(\lambda)$ is continuous on
$[0,\Lambda]$: by induction, $v_{t+1}=v_t/(1+v_t/q)+\sigma_{\mathrm{dr}}^2$ with
$1/q=\varsigma^{-2}\lambda^{2-\alpha}$, which is continuous also at $\lambda=0$, where
it gives $v_{t+1}=v_t+\sigma_{\mathrm{dr}}^2$. By Weierstrass' theorem $v_t$ is a uniform
limit of polynomials, and $E_k(K_m,t)/N_k=\int v_t\,d\mu_m$ converges.

\emph{Betti numbers.} Let $a(t)=e_k(t)/(\sigma_{\mathrm{dr}}^2t)$. By (14), for each $t$,
$\limsup_m\beta_k/N_k\le a(t)$ and $\liminf_m\beta_k/N_k\ge a(t)-r(t)$.
As $r(t)\to0$, the two agree and $a(t)\to b_k$.
\end{proof}

The normalized Betti-number convergence is due to \citet{r7}. Here optimal prediction risk is a continuous spectral statistic at each fixed time. The limiting interpretation uses accumulated drift and the common norm bound; local convergence does not imply exact equality of risks for finite complexes.

\section{Regular coverings and trace-normalized prediction risk}

\subsection{Setting}

Let $X$ be a finite connected complex with $\nu_k$ simplices of order $k$ (if $\nu_k=0$ then $\mathcal E_k\equiv0$, $b_k=0$ and $\Phi_k=0$, and the statements below are empty; assume $\nu_k>0$ in what follows), and
$\tilde X\to X$ a connected regular covering with deck group $\Gamma$.
So $\Gamma$ acts freely on $\tilde X$ with quotient $X$, and Appendix B treats the case
$\Gamma=\mathbb Z^n$ by elementary means. Let $C_k=\ell^2(\Gamma)^{\nu_k}$ be the
square-summable $k$-cochains of $\tilde X$. Then $B_k$ and $L_k$ are matrices over the
group ring $\mathbb Z[\Gamma]$, acting as bounded operators that commute with $\Gamma$.
For such an operator $A$ on $C_k$ let
\[
 \operatorname{tr}_{\Gamma} A=\sum_{i=1}^{\nu_k}
   \langle A1_{\tilde\sigma_i},1_{\tilde\sigma_i}\rangle,\qquad
 \dim_{\Gamma}V=\operatorname{tr}_{\Gamma} P_V
\]
for closed $\Gamma$-invariant $V$ with projection $P_V$. We use the standard facts~\citep{r15}:
$\operatorname{tr}_{\Gamma}(AB)=\operatorname{tr}_{\Gamma}(BA)$;
$\dim_{\Gamma}V=0$ only for $V=0$; monotonicity under inclusion and under
injective bounded $\Gamma$-maps, with $\dim_{\Gamma}$ of the closure of
the image equal to $\dim_{\Gamma}V$;
$\dim_{\Gamma'}=[\Gamma:\Gamma']\dim_{\Gamma}$ for subgroups of finite
index; normality of the trace under decreasing projections (in
particular $G_j(\lambda)\to0$ as $\lambda\to0$, since
$1_{(0,\lambda^2]}(B_j^*B_j)$ decreases to $0$); and equality of spectral
traces away from $0$,
$\operatorname{tr}_{\Gamma}1_{(0,\lambda^2]}(BB^*)
=\operatorname{tr}_{\Gamma}1_{(0,\lambda^2]}(B^*B)$, which also follows
from the $\psi$-argument in the proof of Theorem~11. Let
\[
 b_k:=\dim_{\Gamma}\ker L_k,\qquad G_j(\lambda):=\operatorname{tr}_{\Gamma}
 1_{(0,\lambda^2]}(B_j^*B_j)\quad (j\ge1),\qquad G_0:=0.
\]
$b_k$ is the $k$-th $L^2$-Betti number. Since $B_k^*B_k$ and $B_{k+1}B_{k+1}^*$
have product 0, and $BB^*$ and $B^*B$ have the same spectral traces away from 0,
\begin{equation}
 \operatorname{tr}_{\Gamma}1_{(0,\lambda^2]}(L_k)=G_k(\lambda)+G_{k+1}(\lambda).
 \tag{17}
\end{equation}

\emph{Finite learners.} Suppose $\Gamma=\Gamma_0\supset\Gamma_1\supset\cdots$ are
normal subgroups of finite index $i_m=[\Gamma:\Gamma_m]$ with
$\bigcap_m\Gamma_m=\{1\}$ (they exist if $\Gamma$ is residually finite), and
$X_m=\tilde X/\Gamma_m$. This is a finite learner made of $i_m$ copies of the unit piece.

\begin{jtheorem}[Error per unit piece]
For every $t$, $E_k(X_m,t)/i_m\to\mathcal E_k(t):=\operatorname{tr}_{\Gamma}v_t(L_k)$, and
\[
 \lim_{t\to\infty}\frac{\mathcal E_k(t)}{\sigma_{\mathrm{dr}}^2t}
 =b_k=\lim_{m\to\infty}\frac{\beta_k(X_m)}{i_m}.
\]
The positive-spectrum contribution converges in the iterated limit as well: with
$A_k(X_m,t)=E_k(X_m,t)-\beta_k(X_m)\sigma_{\mathrm{dr}}^2t$,
\begin{equation}
 \lim_{t\to\infty}\lim_{m\to\infty}\frac{A_k(X_m,t)}{i_m}
 =\Phi_k:=\gamma_k+\gamma_{k+1}\in[0,\infty],\qquad
 \gamma_j:=\int_{(0,\infty)}p(\lambda^2)\,dG_j(\lambda).
 \tag{18}
\end{equation}
\end{jtheorem}
\begin{proof}
Let $f$ be a polynomial. The $(i,i)$ entry of $f(L_k)$ is an element
$\sum_g a_g\,g$ of the group ring with finite support. On $X_m$ the group acts through
$\Gamma/\Gamma_m$, so $\operatorname{tr}f(L_k(X_m))/i_m=\sum_i\sum_{g\in\Gamma_m}a_g^{(i)}$.
For large $m$ no $g\ne1$ of the finite supports lies in $\Gamma_m$, and the sum is
$\sum_i a_1^{(i)}=\operatorname{tr}_{\Gamma}f(L_k)$. All norms are bounded by the
$\Lambda$ of (16), so by Weierstrass' theorem this extends to continuous $f$ on
$[0,\Lambda]$, in particular to $v_t$.

Let $\mu$ be the measure $\operatorname{tr}_{\Gamma}1_{\cdot}(L_k)$ on $[0,\Lambda]$.
Then $\mathcal E_k(t)/(\sigma_{\mathrm{dr}}^2t)
=\int v_t(\lambda)/(\sigma_{\mathrm{dr}}^2t)\,d\mu$.
By (13) the integrand is at most 1, equals 1 at $\lambda=0$, and tends to 0 for
$\lambda>0$. Dominated convergence gives the limit $\mu(\{0\})=b_k$.
The statement on $\beta_k(X_m)/i_m$ follows from (14), as in the proof of Theorem 9,
with $\nu_k r(t)$ in place of $r(t)$.

So $\lim_m A_k(X_m,t)/i_m=\int_{(0,\Lambda]} v_t\,d\mu$. For $\lambda>0$, $v_t(\lambda)$
increases to $p(\lambda)$. By monotone convergence the limit is
$\int_{(0,\Lambda]}p\,d\mu$, which is $\gamma_k+\gamma_{k+1}$ by (17).
\end{proof}

The equality $b_k=\lim\beta_k(X_m)/i_m$ is L\"uck's theorem~\citep{r14}. We read it as
follows. In a growing learner, $b_k$ directions per unit piece are \emph{unobservable in the stipulated channel}.
$\Phi_k$ is the positive-spectrum floor per unit piece; order $k$ is
\emph{finite in bulk} (``learnable in bulk'' below) if
$\Phi_k<\infty$. This does not assert $b_k=0$: when $b_k>0$ the
harmonic contribution still grows linearly in $t$. If
$\Phi_k=\infty$, the steady avoidable floors per piece of the $X_m$
are unbounded, being at least $A_k(X_m,t)/i_m$ for every $t$. For
arbitrary $\Gamma$, $\mathcal E_k$ and $\Phi_k$ are trace-defined
covariance densities, not an $\ell^2$-valued stochastic process;
finite quotients justify the trace approximation when the specified
residual tower exists.

\begin{jtheorem}[Index law per unit piece]
For every $\Gamma$ and $t$, $\sum_k(-1)^k\mathcal E_k(t)=\chi(X)\,\sigma_{\mathrm{dr}}^2t$.
In particular $\sum_k(-1)^k b_k=\chi(X)$.
\end{jtheorem}
\begin{proof}
Let $\psi$ be continuous on $[0,\Lambda]$ with $\psi(0)=0$. For $\psi(x)=x\,h(x)$
with a polynomial $h$,
$\operatorname{tr}_{\Gamma}\psi(B^*B)=\operatorname{tr}_{\Gamma}\big(B^*h(BB^*)B\big)
=\operatorname{tr}_{\Gamma}\big(h(BB^*)BB^*\big)=\operatorname{tr}_{\Gamma}\psi(BB^*)$.
These $\psi$ are uniformly dense among the continuous ones that vanish at 0, so the
equality holds for all. As $B_k^*B_k$ and $B_{k+1}B_{k+1}^*$ have product 0,
$\psi(L_k)=\psi(B_k^*B_k)+\psi(B_{k+1}B_{k+1}^*)$. With $\psi=v_t-v_t(0)$ and
$s_j=\operatorname{tr}_{\Gamma}\psi(B_j^*B_j)$ ($s_0=0=s_{\dim X+1}$),
\[
 \sum_k(-1)^k\mathcal E_k(t)=\sum_k(-1)^k\big(v_t(0)\nu_k+s_k+s_{k+1}\big)
 =v_t(0)\sum_k(-1)^k\nu_k=\sigma_{\mathrm{dr}}^2t\,\chi(X).
\]
Divide by $\sigma_{\mathrm{dr}}^2t$ and let $t\to\infty$. The limit $\mathcal E_k(t)/(\sigma_{\mathrm{dr}}^2t)\to b_k$ used here holds for every $\Gamma$, with no residual tower: it is the dominated-convergence computation in the proof of Theorem~10, which involves only the spectral measure $\mu=\operatorname{tr}_{\Gamma}1_{\cdot}(L_k)$; the residual tower in Theorem~10 is needed only for the approximation of $b_k$ by $\beta_k(X_m)/i_m$.
\end{proof}

\subsection{The critical dimension}

\begin{jdefinition}
$a_j:=\liminf_{\lambda\to0}\log G_j(\lambda)/\log\lambda\in[0,\infty]$,
with $a_j=\infty$ if $G_j$ vanishes near 0. The \emph{low-frequency spectral exponent in degree $k$}
is $d_k:=\min(a_k,a_{k+1})$, with $a_0:=\infty$ and $a_j:=\infty$ for $j>\dim X$.
\end{jdefinition}

The $a_j$ are the Novikov--Shubin invariants. For $\Gamma=\mathbb Z^n$ and nodes,
$d_0=n$ (see the proof of Theorem 14).

\begin{jtheorem}
$\gamma_j<\infty$ if and only if $\int_0^1 u^{-(2-\alpha)-1}G_j(u)\,du<\infty$.
So order $k$ is learnable in bulk if $d_k>2-\alpha$, and it is not if $d_k<2-\alpha$.
\end{jtheorem}
\begin{proof}
Write $s=2-\alpha>0$. By (9),
$\sigma_{\mathrm{dr}}\varsigma\lambda^{-s}\le p(\lambda^2)
\le\sigma_{\mathrm{dr}}^2+\sigma_{\mathrm{dr}}\varsigma\lambda^{-s}$,
and $G_j$ is bounded; so $\gamma_j<\infty$ iff $\int_{(0,1]}\lambda^{-s}dG_j<\infty$.
From $\lambda^{-s}=1+s\int_\lambda^1 u^{-s-1}du$ and Tonelli's theorem
\[
 \int_{(0,1]}\lambda^{-s}dG_j(\lambda)=G_j(1)+s\int_0^1 u^{-s-1}G_j(u)\,du.
\]
If $a_j>s$, choose $s<c<a_j$; then $G_j(u)\le u^c$ for small $u$ and the integral
converges. If $a_j<s$, there are $u_n\to0$ with $G_j(u_n)\ge u_n^s$, and we may
assume $2u_{n+1}<u_n$, $2u_1<1$. As $G_j$ is increasing,
\[
 \int_{u_n}^{2u_n}u^{-s-1}G_j(u)\,du
 \ge u_n^s\int_{u_n}^{2u_n}u^{-s-1}du=\frac{1-2^{-s}}{s},
\]
and these intervals are disjoint, so the integral diverges.
\end{proof}

\begin{jtheorem}[Only homotopy matters, for pull-back coverings]
Let $X,Y$ be finite connected complexes with regular $\Gamma$-coverings, and $f:X\to Y$
a homotopy equivalence such that $\tilde X$ is the pull-back of $\tilde Y$.
Then $b_k(X)=b_k(Y)$, $a_k(X)=a_k(Y)$, and $\gamma_k(X)<\infty$ if and only if
$\gamma_k(Y)<\infty$, for all $k$. So the harmonic nullspace dimension per unit, the
dimensions, and learnability in bulk do not depend on the wiring within the homotopy type.
\end{jtheorem}
\begin{proof}
\emph{Chain maps.} Take $f$ cellular, with cellular homotopy inverse $f'$, and fix basepoints. Write $\phi_X:\pi_1(X)\to\Gamma$ and $\phi_Y:\pi_1(Y)\to\Gamma$ for the homomorphisms defining the coverings, so $\ker\phi_X$ and $\ker\phi_Y$ are the subgroups of the coverings. That $\tilde X$ is the pull-back of $\tilde Y$ along $f$ means $\phi_X=\phi_Y\circ f_*$ up to conjugation in $\Gamma$; in particular $f_*(\ker\phi_X)\subset\ker\phi_Y$, which is exactly the lifting criterion, so $f$ lifts to a map $\tilde f:\tilde X\to\tilde Y$, equivariant for the identification of deck groups. For the inverse, $f_*$ is an isomorphism and $f'_*$ is its inverse up to conjugation, so $\phi_X\circ f'_*=\phi_Y$ up to conjugation as well; hence $f'_*(\ker\phi_Y)\subset\ker\phi_X$ and $f'$ likewise lifts to $\tilde f':\tilde Y\to\tilde X$. A homotopy from $f'f$ to $\operatorname{id}_X$
lifts to one from $\tilde f'\tilde f$ to a deck transformation $h$.
Replace $\tilde f'$ by $h^{-1}\tilde f'$; now the homotopy ends at the identity.
Along the lifted homotopy, the intertwining automorphism $\psi$ of $\Gamma$ (defined by $H_t(gx)=\psi_t(g)H_t(x)$) varies continuously in $t$; since $\Gamma$ acts discretely, $\psi_t$ is constant, and at the end of the homotopy $\psi=\operatorname{id}$. Hence $\psi=\operatorname{id}$ throughout, and in particular $\tilde f'\tilde f$ is $\Gamma$-equivariant; since $\tilde f$ is equivariant and $\Gamma$ acts freely, $\tilde f'$ is $\Gamma$-equivariant as well.
Likewise $\tilde f\tilde f'$ is homotopic to a deck transformation $h'$,
which commutes with $\Gamma$. On chains this gives bounded $\Gamma$-maps $F,F'$ that
commute with the maps $B$, and bounded $\Gamma$-maps $D,D'$ with
\begin{equation}
 F'F=1+BD+DB,\qquad FF'=h'+BD'+D'B.
 \tag{19}
\end{equation}

\emph{Betti numbers.} Let $H=\ker L_k=\ker B_k\cap(\operatorname{im}B_{k+1})^\perp$
with projection $P$, for $X$ and for $Y$. For $x\in H_X$, $Fx\in\ker B_k$, so
$Fx=PFx+y$ with $y\in\overline{\operatorname{im}B_{k+1}}$, and
$F'y\in\overline{\operatorname{im}B_{k+1}}$, $PF'y=0$. By (19),
$PF'Fx=P(x+BDx)=x$. So $PF'PFx=x$, and $PF:H_X\to H_Y$ is injective:
$b_k(X)\le b_k(Y)$. In the same way, as $h'$ is invertible and commutes with everything,
$b_k(Y)\le b_k(X)$.

\emph{Spectral densities.} We show: there are $c,\lambda_0>0$ with
$G_k^X(\lambda)\le G_k^Y(c\lambda)$ for $\lambda\le\lambda_0$.
Let $V\subset(\ker B_k)^\perp$ be the spectral subspace of $B_k^*B_k$ on $X$ for
$(0,\lambda^2]$; so $\|Bv\|\le\lambda\|v\|$ on $V$. Let $Q$ be the projection to
$(\ker B_k)^\perp$, for $X$ and for $Y$. For $v\in V$, $Fv=QFv+z$ with $Bz=0$,
so $BF'z=F'Bz=0$ and $QF'z=0$. By (19) and $B_k B_{k+1}=0$,
\[
 QF'QFv=QF'Fv=Qv+QBDv+QDBv=v+QDBv.
\]
Hence $\|v\|\le\|F'\|\|QFv\|+\|D\|\lambda\|v\|$, and for
$\lambda\le\lambda_0:=1/(2\|D\|+1)$, $\|v\|\le 2\|F'\|\|QFv\|$.
So $QF$ is injective on $V$ with closed image $W\subset(\ker B_k)^\perp$,
$\dim_\Gamma W=\dim_\Gamma V=G_k^X(\lambda)$. For $w=QFv$,
\[
 \|Bw\|=\|BFv\|=\|FBv\|\le\|F\|\lambda\|v\|\le c\lambda\|w\|,
 \qquad c:=2\|F\|\|F'\|.
\]
Let $S$ be the spectral subspace of $B_k^*B_k$ on $Y$ for $(0,c^2\lambda^2]$.
If $w\in W$ is orthogonal to $S$ and $w\ne0$, then $\|Bw\|>c\lambda\|w\|$, a contradiction.
So $P_S$ is injective on $W$ and $G_k^X(\lambda)\le\dim_\Gamma S=G_k^Y(c\lambda)$.
The reverse inequality follows with the roles exchanged ($h^{\prime -1}F$ in place of $F$).

Inserting $G^X(\lambda)\le G^Y(c\lambda)$ and its reverse in the definition of $a_k$
and in the integral of Theorem 12, and substituting $u\mapsto cu$, gives the remaining
claims.
\end{proof}

That $b_k$ and $a_k$ are homotopy invariants is due to \citet{r8};
we gave the computation because the finiteness of $\gamma_k$ at the critical value
needs the inequality itself. The same argument with $F=1$ shows that unequal detectors
change nothing: for $\Gamma$-invariant weights in $[w_{\min},w_{\max}]$, $w_{\min}>0$,
one has $\sqrt{w_{\min}}\|Bx\|\le\|W^{1/2}Bx\|\le\sqrt{w_{\max}}\|Bx\|$.

\subsection{Which groups let nodes be learned}

\begin{jtheorem}
Let $\Gamma$ be infinite (as the deck group of a regular covering of a finite complex, $\Gamma$ is finitely generated: the edges of a finite fundamental domain give a finite generating set). Then $b_0=0$, $\Phi_0=\gamma_1$, and:
\begin{enumerate}
 \item[(a)] for $\alpha=0$, nodes are learnable in bulk if and only if $\Gamma$ has no subgroup
 of finite index isomorphic to $\mathbb Z$ or $\mathbb Z^2$;
 \item[(b)] for $0<\alpha\le1$, if and only if $\Gamma$ has no subgroup of finite index
 isomorphic to $\mathbb Z$;
 \item[(c)] for $1<\alpha<2$, always;
 \item[(d)] the spectral gap of $L_0$ stays open if and only if $\Gamma$ is not amenable.
\end{enumerate}
Moreover $\Phi_1\ge\Phi_0$ for every $\alpha$: the total positive-spectrum risk density in degree 1 is at least that in degree 0 (not a per-simplex comparison).
\end{jtheorem}
\begin{proof}
$b_0$. $L_0 f=0$ gives $B_1^*f=0$, so $f$ is constant on the infinite connected
$\tilde X$; being square summable, $f=0$. By (18) and $\gamma_0=0$,
$\Phi_0=\gamma_1$ and $\Phi_1=\gamma_1+\gamma_2\ge\Phi_0$.

\emph{Reduction to a Cayley graph.} Let $Z$ be a second connected graph with a free
$\Gamma$-action and finite quotient. Choose $\Gamma$-equivariant maps $f$ from the
nodes of $\tilde X$ to those of $Z$ and $f'$ back, and for each orbit of edges of
$\tilde X$ (of $Z$) a path in $Z$ (in $\tilde X$) between the images of its ends;
extend equivariantly. For cochains, let $\delta=B_1^*$. The pull-backs satisfy
$\delta f^{\prime *}=f_1^{\prime *}\delta$ with a bounded $f_1^{\prime *}$.
For each orbit of nodes $x$ of $\tilde X$ choose a path from $x$ to $f'f(x)$;
summing $\delta v$ along it gives $f^*f^{\prime *}v=v+D\delta v$ with bounded $D$.
Let $V$ be the spectral subspace of $\delta^*\delta$ on $\tilde X$ for $(0,\lambda^2]$.
For $v\in V$, $\|v\|\le\|f^*\|\|f^{\prime *}v\|+\|D\|\lambda\|v\|$,
so $\|v\|\le2\|f^*\|\|f^{\prime *}v\|$ for small $\lambda$, and
$\|\delta f^{\prime *}v\|\le\|f_1^{\prime *}\|\lambda\|v\|\le c\lambda\|f^{\prime *}v\|$.
As in the proof of Theorem 13, $G_1^X(\lambda)\le G_1^Z(c\lambda)$ (the kernel of
$\delta$ on $Z$ is 0). By symmetry both are comparable. So (a)--(d) need only be checked
on one Cayley graph, or on a graph for a subgroup of finite index, since $\dim_\Gamma$
then changes by a constant factor.

\emph{$\Gamma\supset\mathbb Z^n$ of finite index.} On the standard Cayley graph of
$\mathbb Z^n$, $L_0(\theta)=\sum_l 2(1-\cos\theta_l)$, and
$\frac{4}{\pi^2}|\theta|^2\le L_0(\theta)\le|\theta|^2$ for $|\theta_l|\le\pi$.
$G_1(\lambda)$ is $(2\pi)^{-n}$ times the volume of $\{0<L_0(\theta)\le\lambda^2\}$,
so $c_1\lambda^n\le G_1(\lambda)\le c_2\lambda^n$ for small $\lambda$. By Theorem 12,
$\gamma_1<\infty$ iff $\int_0^1 u^{n-(2-\alpha)-1}du<\infty$ iff $n>2-\alpha$.
For $n=1$ this is $\alpha>1$; for $n=2$ it is $\alpha>0$; for $n\ge3$ it always holds.

\emph{All other infinite groups.} If $\Gamma$ has no finite-index subgroup isomorphic to $\mathbb Z$ or $\mathbb Z^2$, its growth is at least cubic: by Gromov's polynomial-growth theorem together with the Bass--Guivarc'h formula and its strengthening by van den Dries and Wilkie to polynomial bounds along a subsequence~\citep{gromov,vdw}, a finitely generated group either has $|B(e,r)|\asymp r^d$ for some integer $d\ge0$ or satisfies $|B(e,r)|/r^d\to\infty$ for every $d$; in the polynomial case $d=0,1,2$ correspond to finite groups and to groups virtually $\mathbb Z$ and $\mathbb Z^2$, so in all cases $|B(e,r)|\ge cr^3$ for some $c>0$ and all $r\ge1$. The Varopoulos estimate relating volume growth to return probabilities then gives $\langle P^{2n}1_e,1_e\rangle\le Cn^{-3/2}$ for the simple
random walk $P$ on a Cayley graph with $q$ generators (volume growth at least cubic implies the stated return bound; see \citep{r21,vsc,hsc,r23}).
Here $L_0=q(1-P)$. On the range of $1_{(0,\lambda^2]}(L_0)$, $P\ge1-\lambda^2/q$,
so for $\lambda^2\le q/2$
\[
 G_1(\lambda)\le(1-\lambda^2/q)^{-2n}\,\operatorname{tr}_\Gamma P^{2n}
 \le(1-\lambda^2/q)^{-2n}\,C\,n^{-3/2}.
\]
With $n=\lceil q/\lambda^2\rceil$ and $1-x\ge e^{-2x}$ for $0\le x\le\frac{1}{2}$,
the first factor is at most $e^{4n\lambda^2/q}\le e^8$, and $n^{-3/2}\le(\lambda^2/q)^{3/2}$.
So $G_1(\lambda)\le C'\lambda^3$, $a_1\ge3>2-\alpha$, and $\gamma_1<\infty$.

\emph{(d)} $G_1$ vanishes near 0 iff 1 is not in the spectrum of $P$, since 1 is not
an eigenvalue (a square-summable harmonic function on the infinite connected cover is constant, hence zero). By Kesten's theorem~\citep{r12} (see also \citep{r23}), for a symmetric probability measure whose support generates $\Gamma$, the Markov operator satisfies $\|P\|=1$ if $\Gamma$ is amenable and $\|P\|<1$ otherwise. Apply this to the lazy walk $P'=\frac12(I+P)$, whose spectrum $\frac12(1+\sigma(P))$ lies in $[0,1]$, so that $\|P'\|=\sup\sigma(P')$; since the spectrum is closed, $\|P'\|=1$ if and only if $1\in\sigma(P')$, i.e.\ $1\in\sigma(P)$. Hence $1\notin\sigma(P)$ if and only if $\Gamma$ is not amenable.
\end{proof}

For $\alpha=0$ the groups in (a) are exactly the infinite groups with recurrent random
walks. So nodes are learnable in bulk if and only if a random walker on the learner is not
sure to return: P\'olya's dichotomy, for learning.

\subsection{Closed surfaces of Euclidean and hyperbolic topological type}

\begin{jtheorem}
Let $X$ be a triangulated closed connected surface with infinite fundamental group
$\Gamma$, $\tilde X$ its universal covering, and $\alpha=0$.
\begin{enumerate}
 \item[(a)] If $\chi(X)=0$, then $b_0=b_1=b_2=0$ and $\Phi_0=\Phi_1=\Phi_2=\infty$.
 \item[(b)] If $\chi(X)<0$, then $\Phi_0,\Phi_1,\Phi_2<\infty$, the positive spectrum of each universal-cover Laplacian is separated from zero, $b_0=b_2=0$ and $b_1=-\chi(X)=|\chi(X)|$.
\end{enumerate}
So on no closed sheet that grows without limit are pair relations learnable completely.
\end{jtheorem}
\begin{proof}
Passing to the orientable double covering doubles $\chi$ (Euler characteristic is multiplicative under finite coverings), and likewise doubles the $L^2$-Betti numbers $b_k$ and the spectral quantities $\gamma_j$ (not the ordinary Betti numbers of the surface) because $\operatorname{tr}_{\Gamma'}$ for the index-two subgroup $\Gamma'$ counts each unit piece twice ($\dim_{\Gamma'}=[\Gamma:\Gamma']\dim_{\Gamma}$ with $[\Gamma:\Gamma']=2$, and the same scaling for the spectral traces defining $\gamma_j$), so let
$X$ be oriented and orient the triangles coherently. Each edge of $\tilde X$ lies
in exactly two triangles, with opposite incidence numbers. So $B_2$ is, up to signs of
rows, the coboundary $\delta$ of the dual graph, whose nodes are the triangles, joined
across common edges. The dual graph is connected and infinite with free $\Gamma$-action
and finite quotient. Thus $b_2=0$ (a square-summable constant), and by the reduction
in the proof of Theorem 14, $G_2$ is comparable to $G_1$. By that theorem $b_0=0$,
and Theorem 11 gives $b_1=-\chi(X)$.

If $\chi(X)=0$, the classification of closed orientable surfaces gives that $X$ is a torus and $\Gamma=\mathbb Z^2$ (before passing to the double cover, $X$ may be a torus or a Klein bottle, with $\Gamma$ virtually $\mathbb Z^2$); by Theorem 14(a)
$\gamma_1=\infty$, hence $\gamma_2=\infty$, and $\Phi_0=\gamma_1$,
$\Phi_1=\gamma_1+\gamma_2$, $\Phi_2=\gamma_2$. If $\chi(X)<0$, $\Gamma$ is a closed hyperbolic surface group; it contains
a free group of rank 2 (for instance from a pants decomposition, or since a non-elementary hyperbolic group contains a free subgroup) and is therefore not amenable; by Theorem 14(d) $G_1$ and $G_2$ vanish near 0,
so $\gamma_1,\gamma_2<\infty$.
\end{proof}

Thus for the Euclidean topological type the positive-spectrum risk
density diverges in every degree although the harmonic density
vanishes, while for the hyperbolic type the positive spectrum on the
universal cover is separated from zero and the edge harmonic density is
$|\chi|$ per unit. No metric curvature is assigned to an arbitrary
triangulation, and no uniform gap for arbitrary finite quotients follows.

\section{Interpretation and scope}
The harmonic nullspace prevents identification from the stipulated
feedback even without additive noise, while positive-mode noise
amplification depends on the spectral scale. This is an
information-channel statement: it applies to a nonlinear SCNN only
when it has no additional target information; direct labels or
circulation observations change the problem. The uncertainty analogy
is limited to a sharp product inequality between two classical
response quantities; no quantum-mechanical claim is made.

\section{Limits}

\begin{enumerate}
 \item The quantitative bounds assume exact linear feedback (5); harmonic translation invariance holds for specified nonlinear detector potentials, but linearization alone does not justify the quantitative bounds.

 \item Drift is isotropic, with equal strength in all simplices; the index law needs the same
 constants in all orders.

 \item Theorem~16 is an equivalence for $n\le2-\alpha$ only. For larger $n$ constant dimension is still
 sufficient. For general groups Theorem~12 decides all cases except $d_k=2-\alpha$, where
 the integral must be examined.

 \item Learnability in bulk takes large learners at fixed time, then
 large time; finite learners may have very small eigenvalues the limit
 does not see. A uniform bound over all $X_m$ needs more, e.g.\ a
 uniform spectral gap.

 \item Theorem~5 presupposes that a learner has a finite noise--lag pair. For nonlinear networks
 this is not proved; the floor of Theorem~4 does not need it.

 \item Numerical examples are synthetic checks of the exact Gaussian predictor and a fixed linear Hodge update. No independently reproduced nonlinear training benchmark or human-subject experiment is claimed.
\end{enumerate}

\section*{Use of artificial intelligence}

Claude (Anthropic), a large language model, was used substantially in this work: in developing
the framework, in formulating and proving the results, in the literature search, in writing and
running the code, and in drafting the text. The programme of an uncertainty principle
for learning on simplicial complexes, the direction of the work are the author's.
ChatGPT (OpenAI) assisted with mathematical review, reference searches, proof corrections, simulation code and checks, drafting and revision, and preparation of the \LaTeX{} source. Exact model versions were not recorded.

\section*{Data availability}
All reported numerical data are synthetic. The accompanying reproduction script \texttt{reproduce\_\allowbreak verified\_\allowbreak modes.py}, results file \texttt{results.csv} and figure \texttt{verified\_\allowbreak modes.pdf} specify the finite complexes, the fixed seed (20261230), the noise law and the parameters, and regenerate the reported numbers exactly. Previously reported nonlinear-network results are not used as evidence in this revision.

\appendix
\section{Proofs for Sections 2--4}

\begin{jlemma}
Let $\ell\ne 0$ be a linear functional on $\mathbb{R}^d$ and $\varphi:\mathbb{R}^d\to\mathbb{R}$ with $\varphi(y+h)=\varphi(y)$ for all $y$ and all $h\in\ker\ell$. Then $\varphi=\psi\circ\ell$ for a function $\psi:\mathbb{R}\to\mathbb{R}$. If $\varphi\in C^2$ then $\psi\in C^2$.
\end{jlemma}
\begin{proof}
Choose $n$ with $\ell(n)=1$. For $y\in\mathbb{R}^d$, $\ell(y-\ell(y)n)=\ell(y)-\ell(y)=0$, so $\varphi(y)=\varphi(\ell(y)n+(y-\ell(y)n))=\varphi(\ell(y)n)=\psi(\ell(y))$ with $\psi(s):=\varphi(sn)$.
\end{proof}

\begin{jlemma}
Under \textup{(A1)}, $\varphi_\tau(x)=\psi_\tau\big((B_{k+1}^{\top}x)_\tau\big)$.
\end{jlemma}
\begin{proof}
Let $k\ge 1$ and $\tau=\{v_0,\ldots,v_{k+1}\}$ with faces $\sigma_i=\tau\setminus\{v_i\}$, $i=0,\ldots,k+1$. $\varphi_\tau$ is a function of $(x_{\sigma_i})_i\in\mathbb{R}^{k+2}$, invariant under the space $V$ of restrictions of $B_k^\top\theta$. Let $\ell(y)=\sum_i[\sigma_i\!:\!\tau]y_{\sigma_i}$, which is $(B_{k+1}^\top x)_\tau$. We show $V=\ker\ell$.

$V\subset\ker\ell$: $\sum_i[\sigma_i\!:\!\tau](B_k^\top\theta)_{\sigma_i}=\sum_\rho\theta_\rho\sum_\sigma[\rho\!:\!\sigma][\sigma\!:\!\tau]=0$ by (1).

$\dim V\ge k+1$: for $i=1,\ldots,k+1$ put $\rho_i=\tau\setminus\{v_0,v_i\}$. The faces of $\tau$ that contain $\rho_i$ are $\sigma_0$ and $\sigma_i$. So the restriction of $B_k^\top\mathbf{1}_{\rho_i}$ is $[\rho_i\!:\!\sigma_0]\mathbf{1}_{\sigma_0}+[\rho_i\!:\!\sigma_i]\mathbf{1}_{\sigma_i}$. If $\sum_i c_i(\cdots)=0$, the coordinate $\sigma_i$ gives $c_i[\rho_i\!:\!\sigma_i]=0$, so $c_i=0$. These $k+1$ vectors are independent.

Since $\dim\ker\ell=(k+2)-1=k+1$, $V=\ker\ell$, and Lemma 4 applies. For $k=0$, $\tau=\{i,j\}$, $V=\mathbb{R}(1,1)$ and $\ell(y)=\pm(y_j-y_i)$; again $V=\ker\ell$.
\end{proof}

\begin{jlemma}
Under \textup{(A2)}, $\varphi_\rho(x)=\psi_\rho\big((B_kx)_\rho\big)$.
\end{jlemma}
\begin{proof}
Let $\sigma_1,\ldots,\sigma_d$ be the $k$-simplices containing $\rho$. If $d=0$, $\varphi_\rho$ is constant. Let $d\ge 1$, $\ell(y)=\sum_i[\rho:\sigma_i]y_{\sigma_i}=(B_kx)_\rho$. If $d=1$, $\ker\ell=\{0\}$ and Lemma 4 applies. Let $d\ge 2$ and $V$ the span of all $z_\rho^{\sigma_i\sigma_j}$. Then $\ell(z_\rho^{\sigma_i\sigma_j})=[\rho:\sigma_i]^2-[\rho:\sigma_j]^2=1-1=0$, so $V\subset\ker\ell$. The $d-1$ vectors $z_\rho^{\sigma_1\sigma_j}$, $j=2,\ldots,d$, are independent, because the coordinate $\sigma_j$ occurs only in the $j$-th. As $\dim\ker\ell=d-1$, $V=\ker\ell$, and Lemma 4 applies.
\end{proof}

\begin{proof}[Proof of Theorem 2]
We have $\langle x,L_W x\rangle=\sum_\rho w_\rho(B_kx)_\rho^2+\sum_\tau w_\tau(B_{k+1}^\top x)_\tau^2$ and $\langle x,L_k x\rangle=\sum_\rho(B_kx)_\rho^2+\sum_\tau(B_{k+1}^\top x)_\tau^2$, so
\begin{equation}
 w_{\min}\langle x,L_k x\rangle\le\langle x,L_W x\rangle\le w_{\max}\langle x,L_k x\rangle.
 \tag{30}
\end{equation}
For a symmetric positive semidefinite $M$, $Mx=0$ if and only if $\langle x,Mx\rangle=0$ (as $\langle x,Mx\rangle=\|M^{1/2}x\|^2$). By (30) the kernels agree; call them $H$. The smallest positive eigenvalue of $M$ is $\min\{\langle x,Mx\rangle:x\perp\ker M,\|x\|=1\}$. Both minima are over the same set $H^\perp$, and (30) gives the claim.
\end{proof}

\begin{proof}[Proof of Proposition 1]
The gradient of the loss in $w$ is $J^\top L(\hat\omega-\omega^*)$ by the chain rule, and $J^\top g_t$ is its noisy version. Then
\[
 \hat\omega_{t+1}=\omega_{\mathrm b}+Jw_{t+1}
 =\omega_{\mathrm b}+Jw_t-\eta JJ^\top g_t
 =\hat\omega_t-\eta Q(L\hat\omega_t-u_t)
 =(I-\eta QL)\hat\omega_t+\eta Qu_t.
\]
With $X:=\eta QL$, induction on $t$ gives $\hat\omega_t=(I-X)^t\hat\omega_0+\sum_{s=1}^t(I-X)^{s-1}\eta Qu_{t-s}$: the case $t=0$ is trivial, and
\[
\begin{aligned}
 \hat\omega_{t+1}
   &=(I-X)\Big[(I-X)^t\hat\omega_0+\sum_{s=1}^t (I-X)^{s-1}\eta Qu_{t-s}\Big]+\eta Qu_t\\
   &=(I-X)^{t+1}\hat\omega_0+\sum_{s=2}^{t+1}(I-X)^{s-1}\eta Qu_{t+1-s}+\eta Qu_t\\
   &=(I-X)^{t+1}\hat\omega_0+\sum_{s=1}^{t+1}(I-X)^{s-1}\eta Qu_{t+1-s}.
\end{aligned}
\]
It remains to check $\Lambda_t=(I-X)^t$. Since $X=I-(I-X)$,
\[
 \sum_{s=1}^t\Psi_s L=\sum_{s=1}^t(I-X)^{s-1}X
 =\sum_{s=1}^t\big[(I-X)^{s-1}-(I-X)^s\big]=I-(I-X)^t.\qedhere
\]
\end{proof}

\begin{proof}[Proof of Lemma 1]
Insert $u_{t-s}=L\omega_{t-s}^*-\zeta_{t-s}$ and $\omega_{t-s}^*=\omega_t^*-\sigma_{\mathrm{dr}}\sum_{j=t-s}^{t-1}\nu_j e$ into (6):
\[
 \hat\omega_t=\Lambda_t\hat\omega_0+\sum_{s=1}^t\Psi_s L\,\omega_t^*
 -\sigma_{\mathrm{dr}}\sum_{s=1}^t\sum_{j=t-s}^{t-1}\nu_j\Psi_s Le
 -\sum_{s=1}^t\Psi_s\zeta_{t-s}.
\]
Here $\sum_{s\le t}\Psi_s L=I-\Lambda_t$. In the double sum put $j=t-1-a$; then $0\le a\le t-1$ and $j\ge t-s$ means $s\ge a+1$, so it equals $\sum_{a=0}^{t-1}\nu_{t-1-a}\sum_{s=a+1}^t\Psi_s Le=\sum_{a=0}^{t-1}\nu_{t-1-a}(\Lambda_a-\Lambda_t)e$. Also $\Lambda_t\omega_t^*=\Lambda_t\omega_0^*+\sigma_{\mathrm{dr}}\sum_{a=0}^{t-1}\nu_{t-1-a}\Lambda_t e$. Therefore
\[
\begin{aligned}
 \hat\omega_t-\omega_t^*
   &=\Lambda_t\hat\omega_0-\Lambda_t\omega_t^*
   -\sigma_{\mathrm{dr}}\sum_{a=0}^{t-1}\nu_{t-1-a}(\Lambda_a-\Lambda_t)e
   -\sum_{s=1}^t\Psi_s\zeta_{t-s}\\
   &=\Lambda_t(\hat\omega_0-\omega_0^*)
   -\sigma_{\mathrm{dr}}\sum_{a=0}^{t-1}\nu_{t-1-a}\Lambda_a e
   -\sum_{s=1}^t\Psi_s\zeta_{t-s}.
\end{aligned}
\]
Apply $\Pi^\perp$. The three terms are uncorrelated by independence and centering of increments/noise, the first tends to zero in mean square by hypothesis, and the variances of the others are $\sigma_{\mathrm{dr}}^2\sum_{a<t}\|x_a\|^2\to\sigma_{\mathrm{dr}}^2\mathcal{D}$ and $\sum_{s\le t}\operatorname{tr}(\Pi^\perp\Psi_s C\Psi_s^\top\Pi^\perp)\to\mathcal{V}$.
\end{proof}

\section{Commuting periods: homology decides}
$X_\infty$ is a connected, locally finite simplicial complex with a free, orientation-preserving simplicial action of $\mathbb{Z}^n$ and finitely many orbits of simplices; $\nu_k$ is the number of orbits of $k$-simplices, $X=X_\infty/\mathbb{Z}^n$ the unit piece, $X_m=X_\infty/m\mathbb{Z}^n$ the learner of size $m\ge m_0$ ($m_0$ such that $X_m$ is a simplicial complex), $N_k(X_m)=\nu_k m^n$. Choose representatives of the orbits. For $\theta\in\mathbb{T}^n=\mathbb{R}^n/2\pi\mathbb{Z}^n$ let $B_k(\theta)$ be the $\nu_{k-1}\times\nu_k$ matrix
\[
 B_k(\theta)_{ij}=\sum\epsilon\,e^{-i\theta\cdot g},
\]
the sum over all $g\in\mathbb{Z}^n$ and signs $\epsilon$ such that $g\tilde\rho_i$ is a face of $\tilde\sigma_j$ with incidence $\epsilon$. This is the boundary map of $X$ with coefficients in the character $\mathbb{C}_\theta$, and $B_k(\theta)B_{k+1}(\theta)=0$. Put $L(\theta)=B_k(\theta)^*B_k(\theta)+B_{k+1}(\theta)B_{k+1}(\theta)^*$ and
\[
 h_k(\theta):=\dim H_k(X;\mathbb{C}_\theta)=\dim\ker L(\theta).
\]
(The equality is $\ker L(\theta)=\ker B_k(\theta)\cap
(\operatorname{im} B_{k+1}(\theta))^\perp\cong
\ker B_k(\theta)/\operatorname{im} B_{k+1}(\theta)$.)

\emph{Decomposition.} Let $\Theta_m=\{2\pi a/m:a\in\mathbb{Z}^n,-m/2<a_l\le m/2\}$. For $\theta\in\Theta_m$, $v\in\mathbb{C}^{\nu_k}$ put $\varphi_{\theta,v}(g\tilde\sigma_j)=m^{-n/2}e^{i\theta\cdot g}v_j$. This is well defined on $X_m$ since $\theta\cdot mg'\in 2\pi\mathbb{Z}$. These cochains give an orthogonal decomposition of $C_k(X_m)\otimes\mathbb{C}$ into blocks of dimension $\nu_k$, isometric in $v$, by orthogonality of characters and $m^n\nu_k=N_k$. Let $\mathcal{I}$ be the finite set of $(i,j,g',\epsilon)$ such that $g'\tilde\rho_i$ is a face of $\tilde\sigma_j$ with incidence $\epsilon$. Then $g\tilde\rho_i$ is a face of $(g-g')\tilde\sigma_j$ with the same incidence, so
\[
 (B_k\varphi_{\theta,v})(g\tilde\rho_i)=
 \sum_{(i,j,g',\epsilon)}\epsilon\,m^{-n/2}e^{i\theta\cdot(g-g')}v_j
 =\varphi_{\theta,B_k(\theta)v}(g\tilde\rho_i),
 \quad B_k(\theta)_{ij}=\sum_{(i,j,g',\epsilon)\in\mathcal{I}}\epsilon e^{-i\theta\cdot g'}.
\]
So $L$ acts in the block $\theta$ as $L(\theta)=B_k(\theta)^*B_k(\theta)+B_{k+1}(\theta)B_{k+1}(\theta)^*$. By orthogonality, $L_k$ on $X_m$ is unitarily equivalent to $\bigoplus_{\theta\in\Theta_m}L(\theta)$, and $|\Theta_m|=m^n$.

Let $b_k:=\min_\theta h_k(\theta)$; in every block $b_k$ directions
have zero signal.

Learner, drift and noise are as before. By Theorem 4 the least
steady error in a mode with eigenvalue $\lambda$ is $p(\lambda)$ with
\begin{equation}
 \sigma_{\mathrm{dr}}\varsigma\lambda^{\alpha/2-1}\le p(\lambda)
 \le\sigma_{\mathrm{dr}}^2+\sigma_{\mathrm{dr}}\varsigma\lambda^{\alpha/2-1}
 \quad(\lambda>0),\qquad p(0):=\infty.
 \tag{31}
\end{equation}

\begin{jdefinition}
The \emph{positive-spectrum risk per simplex} of order $k$ is
\[
 F_k(m)=\frac{1}{N_k(X_m)}\sum_{\theta\in\Theta_m}\sum_{j:\lambda_j(\theta)>0}p(\lambda_j(\theta)).
\]
Relations of order $k$ are \emph{learnable at scale} if $\sup_m F_k(m)<\infty$ (if $\nu_k=0$ there are no $k$-simplices, $F_k$ is read as $0$, and the order is vacuously learnable at scale). As in \S8, this concerns only the positive-spectrum risk per simplex; exact zero modes are excluded from $F_k$ and their harmonic contribution is accounted separately.
\end{jdefinition}

In a finite quotient the excluded zero modes contribute
$\beta_k(X_m)\sigma_{\mathrm{dr}}^2t$ at time $t$.

\subsection{The theorem}
\begin{jtheorem}
\begin{enumerate}
\item[(a)] If $h_k$ is constant on $\mathbb{T}^n$, then relations of order $k$ are learnable at scale, for every $n$ and $\alpha$. Moreover there is $\delta>0$ with $\lambda_{b_k+1}(\theta)\ge\delta$ for all $\theta$: the spectral gap does not close.
\item[(b)] If $h_k$ is not constant and $n\le 2-\alpha$, they are not learnable at scale: $F_k(m)\to\infty$.
\end{enumerate}
So for $n\le 2-\alpha$: \textup{learnable at scale if and only if $\theta\mapsto\dim H_k(X;\mathbb{C}_\theta)$ is constant.}
\end{jtheorem}
\begin{proof}
The entries of $L(\theta)$ are trigonometric polynomials, and the ordered eigenvalues are continuous, since $|\lambda_j(\theta)-\lambda_j(\theta')|\le\|L(\theta)-L(\theta')\|$.

(a) If $h_k\equiv b_k$, then $\lambda_{b_k+1}(\theta)>0$ for all $\theta$ (if $b_k=\nu_k$ there is nothing to show, $F_k=0$). A continuous positive function on the compact torus has a minimum $\delta>0$. As $\alpha/2-1<0$, (31) gives $p(\lambda_j(\theta))\le\sigma_{\mathrm{dr}}^2+\sigma_{\mathrm{dr}}\varsigma\delta^{\alpha/2-1}$ for $j>b_k$. There are $m^n(\nu_k-b_k)\le N_k$ such terms, so $F_k(m)\le\sigma_{\mathrm{dr}}^2+\sigma_{\mathrm{dr}}\varsigma\delta^{\alpha/2-1}$.

(b) Choose $\theta_0$ with $h_k(\theta_0)\ge b_k+1$ and let $V=\ker L(\theta_0)$. For $v\in V$, $\|v\|=1$: $B_k(\theta_0)v=0$ and $B_{k+1}(\theta_0)^*v=0$. For $\vartheta\in\mathbb{R}^n$ let $c_{(k)}=\sum |g|$ over all terms in the definition of $B_k(\theta)$. From $|e^{-i(\theta_0+\vartheta)\cdot g}-e^{-i\theta_0\cdot g}|\le|\vartheta||g|$, $\|B_k(\theta_0+\vartheta)-B_k(\theta_0)\|\le c_{(k)}\,|\vartheta|$, so
\[
\begin{aligned}
 \langle v,L(\theta_0+\vartheta)v\rangle
 &=\|(B_k(\theta_0+\vartheta)-B_k(\theta_0))v\|^2
 +\|(B_{k+1}(\theta_0+\vartheta)-B_{k+1}(\theta_0))^*v\|^2\\
 &\le c^2|\vartheta|^2,\qquad c^2:=c_{(k)}^2+c_{(k+1)}^2+1.
\end{aligned}
\]
Since $\dim V\ge b_k+1$, the min--max principle gives $\lambda_{b_k+1}(\theta_0+\vartheta)\le c^2|\vartheta|^2$.

Choose a nonzero maximal minor of $L(\theta)$ at its maximal rank $\nu_k-b_k$. It is a Laurent polynomial in $z_\ell=e^{i\theta_\ell}$, and multiplying by a monomial gives a nonzero ordinary polynomial $M(z)$ of total degree $D$. Wherever $M(z)\ne0$, rank is maximal and $\lambda_{b_k+1}(\theta)>0$.

Choose a grid point $\theta_m$ with a lift within distance $\sqrt n\pi/m$ of $\theta_0$. For powers of two $R$ with $R\ge\max(1,2D)$ and $R\le m/4$, use disjoint offset boxes
\[
 Q_R=\{a\in\mathbb Z^n:R\le a_1<2R,\ 0\le a_\ell<R\ (2\le\ell\le n)\}.
\]
Each coordinate ranges over $R$ distinct complex numbers at the shifted grid $\theta_m+2\pi a/m$. On a product grid of this kind, a nonzero polynomial of total degree $D$ vanishes at at most $DR^{n-1}$ points. In one variable this is the root bound. Inductively, view the polynomial in the last variable with degree $d$ and nonzero leading coefficient of degree at most $D-d$. At most $(D-d)R^{n-2}$ tuples annihilate that coefficient, yielding at most $(D-d)R^{n-1}$ points; every other tuple has at most $d$ roots, giving at most another $dR^{n-1}$.

Thus at least $R^n/2$ points per box have $\lambda_{b_k+1}>0$. Their displacements from $\theta_0$ have Euclidean norm at most $5\pi\sqrt n R/m$. By the preceding min--max estimate and (31), writing $s=2-\alpha$, the contribution of each box is at least
\[
 \frac{\sigma_{\mathrm{dr}}\varsigma}{2\nu_k(5\pi c\sqrt n)^s}
  m^{s-n}R^{n-s}.
\]
For $s>n$ fix the first eligible box and let $m\to\infty$. For $s=n$ add the disjoint dyadic boxes, whose number grows logarithmically in $m$. Both bounds diverge, without counting any exact zero eigenvalues.

\end{proof}

\begin{jtheorem}[Homotopy invariance]
Let $f:X\to Y$ be a homotopy equivalence of finite complexes with $\mathbb{Z}^n$-coverings $X_\infty$, $Y_\infty$ such that $X_\infty$ is the pull-back of $Y_\infty$. Then $\dim H_k(X;\mathbb{C}_\theta)=\dim H_k(Y;\mathbb{C}_\theta)$ for all $k,\theta$. So for $n\le 2-\alpha$ learnability at scale is the same for $X$ and $Y$.
\end{jtheorem}
\begin{proof}
Let $\phi_X:\pi_1(X)\to\mathbb{Z}^n$, $\phi_Y:\pi_1(Y)\to\mathbb{Z}^n$ be the homomorphisms of the coverings; pull-back means $\phi_X=\phi_Y f_*$. Replace $f$ by a cellular map and let $f'$ be a cellular homotopy inverse. Then $\phi_X f'_*=\phi_Y f_* f'_*=\phi_Y$ (conjugations do not matter, as $\mathbb{Z}^n$ is abelian). So $f,f'$ lift to $\mathbb{Z}^n$-equivariant cellular maps $\tilde f:X_\infty\to Y_\infty$, $\tilde f':Y_\infty\to X_\infty$. A cellular homotopy from $f'f$ to $\operatorname{id}_X$ lifts to an equivariant homotopy that starts at $\tilde f'\tilde f$ and ends at a lift of $\operatorname{id}_X$, that is, at a translation $g\in\mathbb{Z}^n$; likewise $\tilde f\tilde f'$ is homotopic to a translation $g'$. On cellular chains, which are finitely generated free modules over $\Lambda=\mathbb{Z}[\mathbb{Z}^n]$, this gives $\Lambda$-linear maps with
\[
 f'_{\#} f_{\#}-g=\partial D+D\partial,\qquad
 f_{\#} f'_{\#}-g'=\partial D'+D'\partial.
\]
Apply $\mathbb{C}_\theta\otimes_\Lambda$, i.e.\ replace each group element $g$ by the number $e^{-i\theta\cdot g}$. The identities remain true for the complexes $(B_k(\theta))$. If $\partial z=0$, then $f'_{\#} f_{\#} z-e^{-i\theta\cdot g}z=\partial Dz$. So $f'_{\#} f_{\#}$ acts on $H_k(X;\mathbb{C}_\theta)$ as multiplication by $e^{-i\theta\cdot g}\ne 0$, and $f_{\#} f'_{\#}$ on $H_k(Y;\mathbb{C}_\theta)$ as multiplication by $e^{-i\theta\cdot g'}\ne 0$. Thus $f_{\#}$ is injective and surjective on homology.
\end{proof}

\subsection{Consequences}
\begin{jproposition}[Nodes and edges always fail in low dimension]
Let $n\ge 1$. Then $h_0$ and $h_1$ are not constant. So for $n\le 2-\alpha$ relations of order $0$ and $1$ are never learnable at scale.
\end{jproposition}
\begin{proof}
$k=0$: $f\in\ker B_1(\theta)^*$ corresponds to a function $F$ on the nodes of $X_\infty$ with $F(gx)=e^{i\theta\cdot g}F(x)$ and equal values at the ends of each edge. As $X_\infty$ is connected, $F$ is constant. If $\theta\ne 0$, choose $g$ with $e^{i\theta\cdot g}\ne 1$; then $F=0$. If $\theta=0$, constants are allowed. So $h_0(0)=1$, $h_0(\theta)=0$ for $\theta\ne 0$.

$k=1$: Let $\theta\to 0$, $\theta\ne 0$. By the estimate in the proof of Theorem 16(b) with $\theta_0=0$, the smallest eigenvalue $\mu(\theta)$ of $B_1(\theta)B_1(\theta)^*$ satisfies $0<\mu(\theta)\le c^2|\theta|^2$. If $B_1B_1^* f=\mu f$, $f\ne 0$, then $w=B_1^* f\ne 0$ (as $\|w\|^2=\mu\|f\|^2$), $B_1^*B_1 w=\mu w$, and $B_2^*w=(B_1B_2)^*f=0$. So $\mu(\theta)$ is an eigenvalue of $L_1(\theta)$. Thus $L_1(\theta)$ has positive eigenvalues arbitrarily close to $0$. If $h_1$ were constant this would contradict the gap $\delta$ in Theorem 16(a).
\end{proof}

\begin{jproposition}[Balance]
For all $\theta$, $\sum_k(-1)^k h_k(\theta)=\chi(X)$. If $h_k$ jumps at $\theta_0$ (exceeds $b_k$), then some $h_l$ with $l-k$ odd jumps there too.
\end{jproposition}
\begin{proof}
If some $B_k(\theta)\equiv0$ then $r_k\equiv0$ is already maximal and the minor argument below is vacuous for that $k$; the rank formulae that follow remain valid. With $r_k(\theta)=\operatorname{rank}B_k(\theta)$, $h_k=\nu_k-r_k-r_{k+1}$, and $\sum_k(-1)^k(r_k+r_{k+1})=0$ by cancellation ($r_0=0$, $r_{\dim+1}=0$); so the sum is $\sum(-1)^k\nu_k=\chi(X)$. The set where $r_k$ is maximal is the complement of the common zeros of minors, which are trigonometric polynomials not all zero; the zero set of a nonzero trigonometric polynomial has measure zero. So there is $\theta_1$ at which all $r_k$ are maximal, i.e.\ $h_k(\theta_1)=b_k$ for all $k$. Subtracting, $\sum_k(-1)^k(h_k(\theta_0)-b_k)=0$ with non-negative terms $h_k-b_k$. A positive term needs one of opposite sign.
\end{proof}

Low orders always fail. The new phenomenon is that higher orders need not.

\begin{jexample}[A strip of filled triangles, $n=1$]
Nodes $i\in\mathbb{Z}$, edges $\{i,i+1\}$, $\{i,i+2\}$, triangles $\{i,i+1,i+2\}$. The strip is contractible, $X$ is homotopy equivalent to a circle, and $H_2(X;\mathbb{C}_\theta)=0$ for all $\theta$. By Theorem 16 the relations of order $2$ are learnable at scale and those of order $0$ and $1$ are not (for $\alpha\le 1$). Explicitly:

\emph{Order 0.} Each node has neighbours at distances $\pm 1,\pm 2$: $L_0(\theta)=4-2\cos\theta-2\cos 2\theta$, which is $5\theta^2+O(\theta^4)$ at $0$.

\emph{Order 2.} Adjacent triangles share one edge with sign $+$ in
both, and $(L_2)_{ii}=3$, so $L_2(\theta)=3+2\cos\theta\in[1,5]$.

\emph{Order 1.} $\nu_1=2$, and the non-zero eigenvalues of $B_1^*B_1$ and $B_2B_2^*$ are those of $L_0(\theta)$ and $L_2(\theta)$. As $B_1B_2=0$ the two parts act on orthogonal spaces, so for $\theta\ne 0$ the eigenvalues of $L_1(\theta)$ are $4-2\cos\theta-2\cos 2\theta$ and $3+2\cos\theta$.

For $\alpha=0$ and $\sigma_{\mathrm{dr}}\to 0$ the floor per triangle divided by $\sigma_{\mathrm{dr}}\varsigma$ tends, for $m\to\infty$, to
\[
 \frac{1}{2\pi}\int_0^{2\pi}\frac{d\theta}{3+2\cos\theta}
 =\frac{1}{\sqrt{3^2-2^2}}=\frac{1}{\sqrt 5},
\]
while per node it grows logarithmically in $m$: since
$L_0(\theta)\asymp\theta^2$ on $[-\pi,\pi]$ and
$p(\lambda)\asymp\sigma_{\mathrm{dr}}\varsigma/\sqrt\lambda$ for
small $\lambda$ by (31), the grid points $\theta_a=2\pi a/m$,
$1\le|a|\le m/4$, contribute
$p(L_0(\theta_a))\asymp\sigma_{\mathrm{dr}}\varsigma m/|a|$ each;
summing and dividing by $N_0=m$ gives per-node growth
$\asymp\sigma_{\mathrm{dr}}\varsigma\log m$, with asymptotic
constant $1/(\pi\sqrt5)$ for
$F_0(m)/(\sigma_{\mathrm{dr}}\varsigma\log m)$. The per-node floor
is unbounded, as Theorem~16 requires; the growth is logarithmic, not
linear.
\end{jexample}

\begin{jexample}[Holes rescue the second order, $n=2$, $\alpha=0$]
Let $X$ be a triangulated torus; $X_\infty$ is a triangulated plane. Orient all triangles of $X$ coherently and lift, so that the two triangles at an edge have opposite incidences with it.

\emph{No hole.} For $z\in\ker B_2(\theta)$, $\partial z=0$ forces
$z$ constant along chains of triangles sharing edges, hence constant;
equivariance then gives $z=0$ for $\theta\ne0$, while constants are
allowed at $\theta=0$. So $h_2(0)=1$, $h_2(\theta)=0$ for
$\theta\ne0$: order $2$ is not learnable at scale.

\emph{One hole per cell.} Remove one open triangle $\tau_0$ from
$X$, hence all $g\tau_0$ from the plane. A chain from any remaining
triangle to a removed one ends at a triangle with a free edge, where
$\partial z=0$ forces $z=0$; constancy along the chain gives $z=0$.
Hence $h_2(\theta)=0$ for all $\theta$, and by Theorem 16(a) order
$2$ is learnable at scale.

\emph{The price.} $\chi(X)$ drops from $0$ to $-1$. For $\theta\ne 0$, $h_0=h_2=0$, so $h_1(\theta)=1$ by Proposition 3: now one direction per cell in order $1$ is unobservable.
\end{jexample}

\begin{jremark}
The index law holds in every block $\theta$:
$\sum_k(-1)^k\Phi_k(\theta)=0$ for the non-harmonic floors. Hence
where the nodes diverge, some odd order diverges at the same rate, in
the weighted sense $\sum_k(-1)^k\nu_kF_k(m)=0$ (the weights are
essential; in the strip $F_1=(F_0+F_2)/2$, so the edges carry the
whole divergence).
\end{jremark}

\subsection{Harmonic and positive-spectrum error mechanisms}
Two effects should not be confused. Harmonic directions are
unobservable because the feedback is \emph{relative}; they are counted
by $\beta_k$ and need no noise. The gap, uncertainty relation,
divergence of growing learners and jumps of $h_k$ matter only because
the feedback-noise scale is positive: for $\varsigma=0$ the least
steady error in every mode with $\lambda>0$ is
$\sigma_{\mathrm{dr}}^2$.

\end{document}